%% file: main.tex
\documentclass[10pt,twocolumn,letterpaper]{article}
\input{settings}
\title{{\sysname: Training Diversity Improves\\Residual Policy Generalization for Dexterous Retargeting}}
\author{Jin-Chuan~Shi\textsuperscript{*}, Yangjinhui~Xu\textsuperscript{*}, Liyang~Li, Muzhi~Zhu\\
Jiadong~Hong, Yue~Hu, Hao~Chen\textsuperscript{\textdagger}, Chunhua~Shen\textsuperscript{\textdagger}\\
State Key Lab of CAD \& CG, Zhejiang University\\
{\small \textsuperscript{*}Equal contribution.\quad\textsuperscript{\textdagger}Corresponding authors.}}
\hypersetup{pdftitle={ReDexT: Training Diversity Improves Residual Policy Generalization for Dexterous Retargeting},pdfauthor={Jin-Chuan Shi, Yangjinhui Xu, Liyang Li, Muzhi Zhu, Jiadong Hong, Yue Hu, Hao Chen, Chunhua Shen}}

\makeatletter
\AtEndDocument{%
  \begingroup
  \edef\@currentlabel{\arabic{figure}}\label{split-main-lastfigure}%
  \edef\@currentlabel{\arabic{table}}\label{split-main-lasttable}%
  \edef\@currentlabel{\arabic{equation}}\label{split-main-lastequation}%
  \endgroup}
\AddToHook{cmd/@maketitle/after}{\input{sec/main/figures/teaser}}
\makeatother
\begin{document}
\maketitle
\input{sec/main/abstract}
\input{sec/main/introduction}
\input{sec/main/figures/pipeline}
\input{sec/main/related_work}
\input{sec/main/method}
\input{sec/main/tables/comparison}
\input{sec/main/tables/initial_training}
\input{sec/main/tables/task_expansion}
\input{sec/main/figures/method_comparison}
\input{sec/main/implementation}
\input{sec/main/experiments}
\input{sec/main/conclusion}
\clearpage
\input{sec/main/llm_statement}
{\small

\input{main.bbl}
}
\clearpage
\restoresupplementfloatspacing
\maketitlesupplementary
\appendix
\input{sec/supp/implementation}
\input{sec/supp/evaluation}

\end{document}

%% file: settings.tex
\PassOptionsToPackage{table}{xcolor}
\usepackage[pagenumbers]{cvpr}
\input{preamble}
\definecolor{cvprblue}{rgb}{0.21,0.49,0.74}
\usepackage[pagebackref,breaklinks,colorlinks,allcolors=cvprblue,hypertexnames=false]{hyperref}

\makeatletter
\patchcmd{\@maketitle}{\vskip .375in}{\vskip 0pt}{}{}
\patchcmd{\@maketitle}{\vspace*{24pt}}{\vspace*{4pt}}{}{}
\patchcmd{\@maketitle}{\vspace*{12pt}}{\vspace*{7pt}}{}{}
\makeatother

\edef\restoresupplementfloatspacing{%
  \textfloatsep=\the\textfloatsep\relax
  \dbltextfloatsep=\the\dbltextfloatsep\relax
  \floatsep=\the\floatsep\relax
  \dblfloatsep=\the\dblfloatsep\relax
}

%% file: preamble.tex
\usepackage{tabularx}
\usepackage{xspace}
\usepackage{amsmath,amsfonts,bm}
\usepackage{refcount}
\usepackage{needspace}
\newcommand{\sysname}{\mbox{\textnormal{\textsc{ReDexT}}}\xspace}

\makeatletter
\newcommand{\tablesd}[1]{%
  \,\mbox{\normalfont
    \fontsize{\dimexpr\f@size pt-1pt\relax}{\baselineskip}\selectfont
    \mathversion{normal}\ensuremath{\pm#1}}}
\makeatother

\definecolor{resultfirst}{HTML}{BED8C6}
\definecolor{resultsecond}{HTML}{D9E8DE}
\definecolor{resultthird}{HTML}{EDF4EF}
\providecommand{\firstrank}{\cellcolor{resultfirst}}
\providecommand{\secondrank}{\cellcolor{resultsecond}}
\providecommand{\thirdrank}{\cellcolor{resultthird}}

%% file: sec/main/figures/teaser.tex
\par
\begin{minipage}{\textwidth}
  \captionsetup{type=figure}
  \centering
  \includegraphics[width=\linewidth]{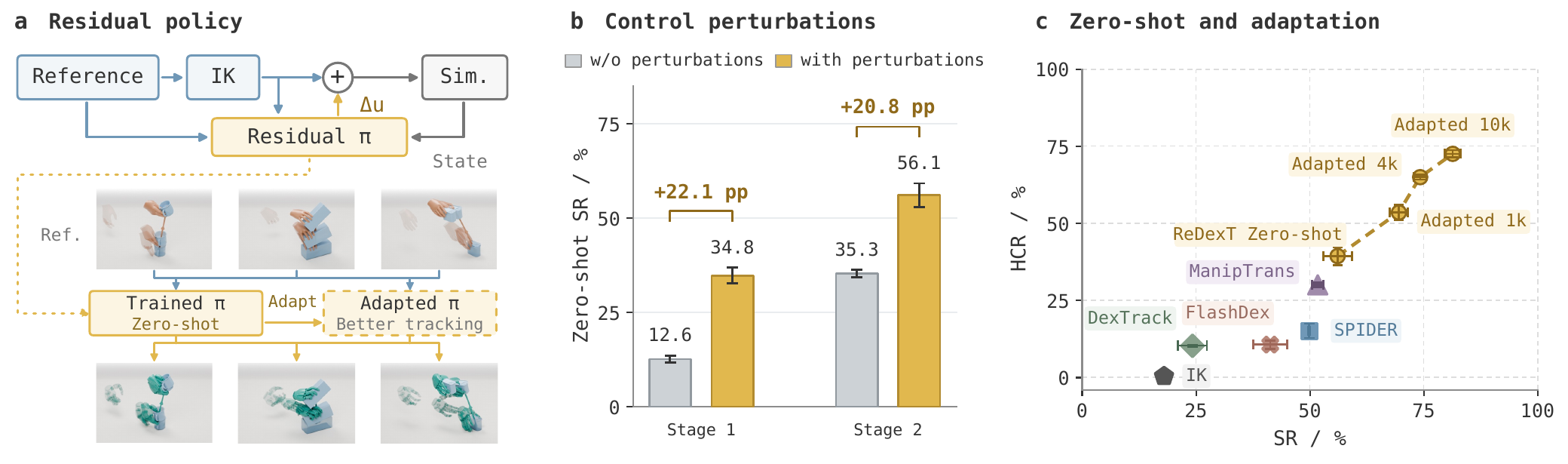}
  \vspace{-3mm}
  \caption{\sysname is our method for dexterous motion retargeting using a shared residual policy.
  a: The policy adjusts IK-generated commands using reference motion and execution states, enabling zero-shot execution and further refinement through adaptation.
  b: Perturbing control commands during training improves zero-shot success in both stages.
  c: Zero-shot \sysname achieves the highest SR and HCR among the compared methods, with further gains as adaptation progresses.
  The dashed line connects zero-shot execution and adaptation checkpoints from the same runs.
  SR and HCR denote success rate and horizon completion rate.
  Error bars show three-seed sample SD.}
  \label{fig:teaser}
\end{minipage}
\par\bigskip

%% file: sec/main/abstract.tex
\begin{abstract}
Dexterous retargeting requires robot hands to reproduce human manipulation despite differences in hand morphology and contact geometry.
Kinematic mappings provide robot commands, but preserving the demonstrated object motion often requires further optimization for each trajectory.
We present \sysname, a shared residual policy that adjusts these commands using the execution state and reference motion.
Our training combines control augmentation with broader motion coverage to improve generalization to new trajectories.
We first perturb successful optimized control sequences while retaining their motion targets, then expand training to additional trajectories using inverse-kinematics commands.
On 256 benchmark cases in single-hand simulation, \sysname achieves $56.12\%$ zero-shot success, compared with $51.72\%$ for ManipTrans and $49.87\%$ for SPIDER.
Adapting one policy on the evaluated targets raises success to $81.38\%$ after 10k updates.
Single-trajectory adaptation raises unseen-object success from $28.25\%$ to $60.45\%$ in 7.3 minutes per trajectory on average.
Ablations identify control augmentation and motion coverage as the main contributors to zero-shot performance.
Separately trained policies extend the procedure to four additional robot hands.
\mbox{Project page: \href{https://aim-uofa.github.io/ReDexT/}{aim-uofa.github.io/ReDexT}.}
\end{abstract}

%% file: sec/main/introduction.tex
\section{Introduction}
\label{sec:introduction}

Dexterous retargeting converts human hand-object motion into robot behavior~\citep{antotsiou2018task,qin2022dexmv}.
Human motion datasets provide diverse examples of manipulation~\citep{chao2021dexycb,zhan2024oakink2}, but differences in hand morphology make it difficult for a robot to reproduce the contacts in a demonstration.
Inverse kinematics, or IK, maps the reference motion to robot joint configurations without ensuring that the resulting contacts produce the desired object motion.
Physics-based methods such as SPIDER~\citep{pan2025spider} address this problem by optimizing controls for individual trajectories in simulation.
A shared policy offers a way to execute new trajectories without repeating this optimization, as illustrated in Figure~\ref{fig:teaser}.

Residual policies combine existing control commands with learned adjustments based on the execution state~\citep{silver2018residual,johannink2019residual}.
DexH2R~\citep{zhao2025dexh2r} and DexTrack~\citep{liu2025dextrack} use shared policies to track kinematic references, while FlashDexRetarget~\citep{flashdexretarget26} trains one policy across multiple motions.
These approaches establish that a policy can serve multiple trajectories.
We study how the controls and motions encountered during training affect its ability to retarget new trajectories without policy updates.

Successful optimized controls provide a useful starting point for residual-policy training because they already produce the desired interaction.
A policy trained only around these controls, however, encounters a limited range of execution errors.
At deployment, IK-generated commands can produce different contacts and object motion, and new trajectories introduce further variation in the required behavior.
This motivates training that varies the control commands while retaining the motion targets, then broadens the set of reference motions.

We introduce \sysname, a shared residual policy trained through control augmentation and task expansion.
Stage~1 perturbs successful SPIDER control sequences on a seed set of trajectories.
Temporally correlated perturbations expose the policy to varied execution errors, and their scale increases with training progress.
In Stage~2, task expansion selects additional trajectories through policy rollouts and continues training with perturbed IK commands.
The policy uses the robot and object states, reference motion, and current base command to predict a residual command.
After training, it executes new trajectories with IK commands and can be further adapted on a collection of target motions or an individual reference.

On a 256-case benchmark in simulation, \sysname achieves $56.12\%$ zero-shot success and $39.32\%$ horizon completion over three training seeds.
Control augmentation and broader motion coverage produce the clearest gains, while candidate selection has a smaller effect.
Adaptation on the evaluated targets raises success to $81.38\%$ and horizon completion to $72.53\%$ after 10k updates.
Single-trajectory adaptation improves unseen-object tracking within minutes per reference.
Quantitative and qualitative results with separately trained policies extend the procedure to four additional robot hands.

Our contribution is a training framework that combines control augmentation with broader motion coverage for zero-shot dexterous retargeting.
It uses successful optimized controls to begin training and extends the policy to IK-generated commands through continued learning on additional trajectories.
Controlled experiments identify how control variation and motion coverage improve zero-shot execution and quantify the gains and time costs of shared target-set and single-trajectory adaptation.

%% file: sec/main/figures/pipeline.tex
\begin{figure*}[!t]
  \centering
  \includegraphics[width=\textwidth,trim=0bp 14bp 0bp 26bp,clip]{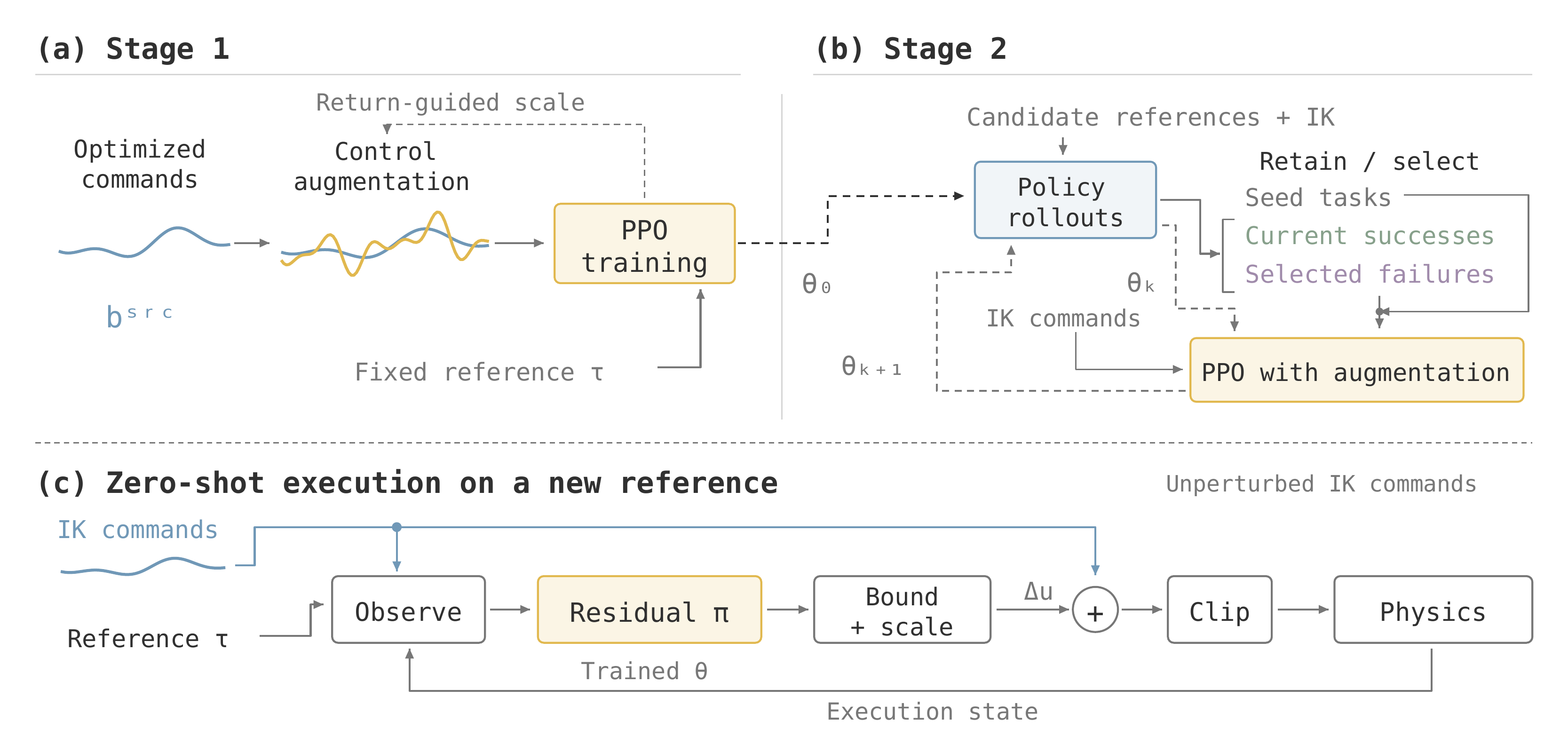}
  \vspace{-3mm}
  \caption{\sysname trains a shared residual policy through control augmentation and task expansion.
  a: Stage~1 perturbs successful optimized commands while retaining the reference motion, exposing the policy to varied execution errors.
  b: In Stage~2, policy rollouts with IK commands select additional motions for continued training with control augmentation.
  c: At deployment, the policy uses the execution state, reference motion, and IK command to predict a residual command for zero-shot retargeting.
  Dashed arrows indicate policy updates and checkpoint transfers between stages.}
  \label{fig:pipeline}
\end{figure*}

%% file: sec/main/related_work.tex
\section{Related Work}

\paragraph{Dexterous retargeting and trajectory generation.}
Retargeting must preserve the demonstrated interaction despite differences between human and robot hands.
Geometric methods use keypoint and object-relative objectives to map human motion to robot configurations for imitation and teleoperation~\citep{antotsiou2018task,qin2022dexmv,handa2020dexpilot,qin2023anyteleop}.
Reconstruction methods such as AGILE~\citep{shi2026agile} provide interaction geometry and motion as inputs to this process.
To obtain physically executable behavior, subsequent methods optimize or learn controls in simulation~\citep{chen2024object,mandi2025dexmachina}.
SPIDER~\citep{pan2025spider} optimizes each control sequence and also trains residual policies over optimized controls for humanoid motion.
CHORD~\citep{zhu2026learning} instead guides reinforcement learning through contact-wrench matching.
ManipTrans~\citep{li2025maniptrans} combines a generalist imitator with trajectory-specific residual refinement.
We initially train on successful SPIDER commands, then train a shared policy to execute new motions with IK commands.

\paragraph{Shared policies for dexterous retargeting.}
Shared tracking policies reduce the need to learn a separate controller for every motion.
DexH2R~\citep{zhao2025dexh2r} predicts residuals conditioned on desired hand-object motion, and DexTrack~\citep{liu2025dextrack} combines reinforcement learning with action imitation from demonstrations obtained through trajectory-specific homotopy optimization.
DexTrack evaluates generalization to unseen trajectories and objects.
FlashDexRetarget~\citep{flashdexretarget26} uses off-policy reinforcement learning and geometric interaction supervision, while AdaDexTrack~\citep{adalibieke2026adadextrack} augments a generalist tracker with online modulation of references, object representations, and positional targets.
Our study focuses on training diversity: we perturb base commands at fixed motion targets, then expand motion coverage through on-policy training with IK commands.

\paragraph{Residual learning and training diversity.}
Residual policy learning augments an existing controller with learned action offsets~\citep{silver2018residual,johannink2019residual}.
Demonstrations and skill priors can supply the initial behavior~\citep{alakuijala2021residual,rana2023residual}, while online correction and policy refinement improve execution~\citep{jiang2024transic,yuan2025policy}.
Residual Flow Steering~\citep{su2026rfs} extends action correction to latent-space steering of a flow-matching policy.
The diversity of training experience is also important: ResDex~\citep{huang2025efficient}, UniDexGrasp~\citep{xu2023unidexgrasp}, and UniDexGrasp++~\citep{wan2023unidexgrasp++} train across objects, and Dexplore~\citep{xu2025dexplore} guides exploration around motion references.
CyberDemo~\citep{wang2024cyberdemo}, DexMimicGen~\citep{jiang2025dexmimicgen}, and DexFlyWheel~\citep{zhu2025dexflywheel} expand demonstrations through augmentation or iterative generation.
Probe, Learn, Distill~\citep{xiao2026self} uses residual-policy rollouts to train a vision-language-action policy through distillation.
In \sysname, augmentation changes the commands used for simulator interaction, and policy rollouts select reference motions for further reinforcement learning.

%% file: sec/main/method.tex
\section{Method}
\label{sec:method}

\sysname learns a residual policy that adjusts IK-generated commands to track human hand-object motion in simulation.
Stage~1 uses successful optimized controls so that early training can focus on correcting tracking errors introduced by control perturbations.
Stage~2 then broadens motion coverage and trains with IK commands, exposing the policy to the control source used at deployment.
Figure~\ref{fig:pipeline} shows the two training stages and zero-shot execution.

\subsection{Problem Formulation and Base Commands}
\label{sec:problem}
\label{sec:data}

A task $i$ specifies a robot-object instance, an initial simulator state, and a reference trajectory $\tau_i$ of desired object, wrist, and fingertip states.
The base command sequence $\bm{b}_i$ supplies position targets for the wrist and finger actuators.
Its active scoring length is $T_i$ frames.
Every task has an IK command sequence $\bm{b}^{\mathrm{IK}}_i$, computed offline using robot geometry and joint limits without optimizing contact forces or dynamic feasibility.
Seed tasks additionally provide a successful optimized command sequence $\bm{b}^{\mathrm{src}}_i$ aligned with the reference motion.
These optimized sequences serve as the base commands during Stage~1.
We denote the disjoint seed and candidate task sets by $\mathcal{D}_{\mathrm{seed}}$ and $\mathcal{C}$.
The optimized sequences are generated by SPIDER~\citep{pan2025spider} and must pass the success criterion below.
Candidate trajectories expand the training pool using IK commands.

At step $t$, a shared stochastic policy samples $\bm{a}_t\sim\pi_\theta(\cdot\mid\bm{o}^{\pi}_{i,t})$.
Let $\widehat{\bm{b}}_{i,t}$ denote the base command used at step $t$, with curriculum perturbations during training and no perturbation during evaluation.
The applied control is
\begin{equation}
  \bm{u}_t = \operatorname{clip}\!\left(
  \widehat{\bm{b}}_{i,t}
  + \bm{D}\operatorname{clip}(\bm{a}_t,-1,1),
  \bm{u}_{\min},\bm{u}_{\max}\right),
  \label{eq:residual-control}
\end{equation}
where the diagonal matrix $\bm{D}$ scales residuals by actuator ranges and control coefficients.
The controller applies this command at each step $t\geq1$.

A mean-error object-tracking criterion evaluates valid recorded rollouts against reference frames at corresponding simulation times.
Let $\bar e_p$ and $\bar e_R$ be the worst, across active objects, time-averaged translation and geodesic rotation errors.
A rollout with control sequence $\bm{u}$ succeeds iff
\begin{equation}
  \operatorname{Succ}(\tau_i,\bm{u})
  = \mathbf{1}[\bar e_p\leq 0.10\ \mathrm{m}
  \ \wedge\ \bar e_R\leq 0.50\ \mathrm{rad}].
  \label{eq:success-oracle}
\end{equation}
This criterion screens source controls, identifies successful candidates, and evaluates tracking.
Full-horizon completion is measured separately.

\subsection{Shared Residual Control}
\label{sec:policy}

Identical tracking errors may require different corrective actions across tasks.
We therefore condition the residual policy on the execution state, base command, and upcoming reference motion.
The shared observation features $\bm{x}_{i,t}$ include hand joint positions and velocities, object pose and velocity, wrist and robot-body poses, reference poses, and object and wrist tracking errors.
They also include reference fingertip positions, object-surface proximity, object scale, and the active base command.
The policy uses offline motion references and receives execution states from the simulator.
We center world-frame positions on the wrist translation specified by the base command and express body and proximity features in wrist coordinates.
The future-reference token $\bm{z}^{\mathrm{future}}_{i,t}$ encodes 16 target frames spanning $0.15$\,s.
We apply a discrete cosine transform to relative object, wrist, and fingertip motion and retain the first eight coefficients per feature.
The actor and critic inputs are
\begin{equation}
  \bm{o}^{\pi}_{i,t}=
  [\bm{x}_{i,t-\delta},\bm{z}^{\mathrm{future}}_{i,t-\delta}],
  \qquad
  \bm{o}^{V}_{i,t}=
  [\bm{x}_{i,t},\bm{z}^{\mathrm{future}}_{i,t},\phi_{i,t},\bm{\eta}_i],
  \label{eq:policy-observations}
\end{equation}
Here $\delta$ is sampled uniformly from the available frames at delays of zero to two steps, $\phi_{i,t}$ is normalized trajectory phase, and $\bm{\eta}_i$ contains object mass and diagonal inertia, available only to the critic.
A Gaussian MLP actor predicts the residual in Equation~\ref{eq:residual-control}.
The same policy is shared across tasks throughout training and executes new trajectories without further updates in the zero-shot setting.
The reward combines object tracking, progress, contact agreement, and action regularization:
\begin{equation}
\begin{split}
  r_{i,t}={}&w_t\left[\exp(-15e_p)+\exp(-3e_R)+2s_t^2\right]\\
  &+r_{i,t}^{\mathrm{contact}}-0.2\max(\lVert\bm a_t\rVert_2-1,0).
\end{split}
\label{eq:reward}
\end{equation}
Here $e_p$ and $e_R$ are post-step object errors in meters and radians, and $s_t$ is normalized reference progress.
The weight $w_t$ is two when $e_p<0.05$\,m and $e_R<0.30$\,rad, and one otherwise.
The contact term rewards agreement with reference fingertip-to-surface distances and penalizes missed contacts.
Action regularization penalizes the unclipped Gaussian sample.
PPO~\citep{schulman2017ppo} maximizes the discounted return averaged over active tasks at each temporal augmentation scale.

\subsection{Stage 1: Training on Seed Motions}
\label{sec:curriculum}

During Stage~1, we train on the seed tasks by perturbing their successful optimized command sequences while keeping the reference trajectories fixed.
The resulting rollouts expose the policy to different execution errors for the same desired motion.
We use correlated noise:
\begin{equation}
  \bm{n}_t=\rho\bm{n}_{t-1}+\sqrt{1-\rho^2}\bm{\epsilon}_t,
  \qquad
  \widehat{\bm{b}}_{i,t}=\bm{b}_{i,t}
  +c(\alpha)\,\frac{\bm{D}}{2}\bm{n}_t,
  \label{eq:base-noise}
\end{equation}
where $\bm{\epsilon}_t\sim\mathcal{N}(\bm{0},\bm{I})$, $\rho\in[0,1)$ controls temporal correlation, and $c(\alpha)\in[0,1]$ sets the noise scale at curriculum state $\alpha$.
The perturbation scale is $c(\alpha)\bm{D}/2$, half the residual scale at maximum curriculum difficulty.
Gaussian noise is unbounded, and the composed control is clipped to actuator limits.
The perturbed control enters the observation before history sampling: the actor sees its delayed value as in Equation~\ref{eq:policy-observations}, while control composition uses the current value.
Evaluation uses the original IK commands and disables both observation delay and control perturbations.

We increase control variation gradually according to training returns.
Stage~1 begins at zero noise.
Difficulty advances only after the mean of per-task return estimates stabilizes.
If the return trend falls below a predefined threshold, training returns to the preceding anchor checkpoint and tries an intermediate noise level.

\subsection{Stage 2: Task Expansion and Deployment}
\label{sec:flywheel}

In Stage~2, we continue training the same policy on the seed tasks and selected candidate trajectories.
Both groups use IK-generated commands with the inherited perturbation curriculum.
Each round retains the seeds and revisits currently successful candidates, while selected failures provide experience on unresolved tasks.
Policy rollouts with unperturbed IK commands determine which candidates enter the next round.
Let $\theta_k$ be the checkpoint after round $k$, with $\theta_0$ obtained from Stage~1.
For each candidate, we evaluate one rollout using the mean residual action and its original IK commands.
$\operatorname{Rollout}(\pi,\bm{b})$ denotes the resulting applied-control sequence.
The current success set is
\begin{equation}
  \mathcal{G}_k
  =\left\{i\in\mathcal{C}:\operatorname{Succ}\!\left(
    \tau_i,\operatorname{Rollout}(\pi_{\theta_k},
    \bm{b}^{\mathrm{IK}}_i)\right)=1\right\}.
\label{eq:current-success-set}
\end{equation}

To obtain training experience on failed tasks, we include up to $B=64$ current failures.
With $\mathcal{F}_k=\mathcal{C}\setminus\mathcal{G}_k$ and $M_k=\min(B,|\mathcal{F}_k|)$, selection and the next-round task set are
\begin{equation}
  \begin{aligned}
  \mathcal{H}_{k+1}&=\operatorname{Select}(\mathcal{F}_k,M_k),
  \qquad |\mathcal{H}_{k+1}|=M_k,\\
  \mathcal{T}_{k+1}&=\mathcal{D}_{\mathrm{seed}}
  \cup\mathcal{G}_k\cup\mathcal{H}_{k+1}.
  \end{aligned}
  \label{eq:flywheel}
\end{equation}
We select failed trajectories with the lowest tracking error normalized by the success thresholds.
We compare this rule with uniform random selection and other task-set choices in Section~\ref{sec:exp-flywheel}.
Each round starts from $\theta_k$ and collects fresh on-policy experience using the original IK commands for every selected task, including the seeds, with the inherited perturbation curriculum.
After selection rollouts determine the training set, policy updates use fresh simulator interactions with the original IK commands.

At deployment, base commands are computed by IK for each new reference trajectory.
Zero-shot execution uses the trained policy's mean residual action in Equation~\ref{eq:residual-control}, with control perturbations and observation delay disabled.
Adaptation continues PPO on the target set using one shared policy, with the same residual formulation and reward.

%% file: sec/main/tables/comparison.tex
\begin{table*}[!t]
\centering
\caption{Retargeting performance on 256 benchmark cases, with shared target-set adaptation reported separately.
SR, Strict-SR, and HCR are percentages.
$\mathrm{Pos}_{\mathrm{succ}}$ and $\mathrm{Rot}_{\mathrm{succ}}$ measure errors over successful rollouts in cm and rad.
\sysname, SPIDER, ManipTrans, DexTrack, and FlashDexRetarget report three-seed mean $\pm$ sample SD.
Greens mark the top three column means in the upper comparison block.
Adaptation results have no ranking highlights.}
\vspace{-2mm}
\label{tab:retargeting-comparison}
\label{tab:main-comparison}
\label{tab:internal-comparison}
\footnotesize
\setlength{\tabcolsep}{3pt}
\begin{tabular*}{\linewidth}{@{\extracolsep{\fill}}llccccc@{}}
\toprule
Method & Target fitting & SR $\uparrow$ & Strict-SR $\uparrow$ & HCR $\uparrow$ & $\mathrm{Pos}_{\mathrm{succ}}$ $\downarrow$ & $\mathrm{Rot}_{\mathrm{succ}}$ $\downarrow$ \\
\midrule
IK-only & None & $17.97$ & $3.91$ & $0.39$ & $6.21$ & $0.256$ \\
SPIDER & Per-trajectory & \thirdrank $49.87\tablesd{0.23}$ & \thirdrank $29.69\tablesd{2.17}$ & \thirdrank $15.10\tablesd{2.29}$ & $4.90\tablesd{0.15}$ & \thirdrank $0.180\tablesd{0.005}$ \\
ManipTrans & Per-trajectory & \secondrank $51.72\tablesd{1.19}$ & \secondrank $41.39\tablesd{1.22}$ & \secondrank $30.04\tablesd{0.72}$ & \thirdrank $2.29\tablesd{0.06}$ & \secondrank $0.156\tablesd{0.003}$ \\
DexTrack & None & $24.22\tablesd{3.20}$ & $16.67\tablesd{1.37}$ & $10.29\tablesd{0.23}$ & $3.60\tablesd{0.20}$ & $0.245\tablesd{0.011}$ \\
FlashDexRetarget & None & $41.28\tablesd{3.69}$ & $23.18\tablesd{1.26}$ & $10.68\tablesd{1.37}$ & \firstrank $1.75\tablesd{0.02}$ & $0.268\tablesd{0.116}$ \\
\sysname Zero-shot & None & \firstrank $56.12\tablesd{3.13}$ & \firstrank $48.70\tablesd{2.15}$ & \firstrank $39.32\tablesd{2.88}$ & \secondrank $1.95\tablesd{0.11}$ & \firstrank $0.144\tablesd{0.006}$ \\
\midrule
\sysname Adapted 1k & Shared & $69.53\tablesd{2.03}$ & $64.97\tablesd{1.63}$ & $53.52\tablesd{2.44}$ & $1.60\tablesd{0.08}$ & $0.116\tablesd{0.007}$ \\
\sysname Adapted 4k & Shared & $74.22\tablesd{1.35}$ & $70.96\tablesd{0.81}$ & $64.97\tablesd{0.81}$ & $1.36\tablesd{0.02}$ & $0.094\tablesd{0.003}$ \\
\sysname Adapted 10k & Shared & $81.38\tablesd{1.76}$ & $78.12\tablesd{0.39}$ & $72.53\tablesd{1.19}$ & $1.24\tablesd{0.04}$ & $0.083\tablesd{0.004}$ \\
\bottomrule
\end{tabular*}
\end{table*}

%% file: sec/main/tables/initial_training.tex
\begin{table*}[!t]
\centering
\caption{Control augmentation, base-command choice, and policy inputs affect zero-shot retargeting and adaptation.
Each variant is trained for 50k updates in Stage~1, then adapted from its own checkpoint.
Values are three-seed mean $\pm$ sample SD in percent.
Greens mark the top three column means.}
\vspace{-2mm}
\label{tab:training-evidence}
\footnotesize
\setlength{\tabcolsep}{2pt}
\begin{tabular*}{\linewidth}{@{\extracolsep{\fill}}lcccccccc@{}}
\toprule
 & \multicolumn{2}{c}{Zero-shot} & \multicolumn{2}{c}{Adapted 2k} & \multicolumn{2}{c}{Adapted 4k} & \multicolumn{2}{c}{Adapted 10k} \\
\cmidrule(lr){2-3}\cmidrule(lr){4-5}\cmidrule(lr){6-7}\cmidrule(lr){8-9}
Variant & SR $\uparrow$ & HCR $\uparrow$ & SR $\uparrow$ & HCR $\uparrow$ & SR $\uparrow$ & HCR $\uparrow$ & SR $\uparrow$ & HCR $\uparrow$ \\
\midrule
Stage~1 & \firstrank $34.77\tablesd{2.07}$ & \firstrank $17.84\tablesd{2.60}$ & \firstrank $66.15\tablesd{2.83}$ & \firstrank $52.86\tablesd{0.81}$ & \firstrank $73.18\tablesd{2.15}$ & \firstrank $60.03\tablesd{0.98}$ & \firstrank $80.73\tablesd{1.37}$ & \firstrank $72.40\tablesd{2.35}$ \\
w/o control augmentation & $12.63\tablesd{0.98}$ & $1.56\tablesd{0.68}$ & $45.96\tablesd{5.69}$ & $30.21\tablesd{6.06}$ & $53.39\tablesd{6.35}$ & $38.28\tablesd{4.69}$ & $62.11\tablesd{5.08}$ & $50.52\tablesd{4.44}$ \\
w/o object geometry & $25.78\tablesd{1.03}$ & $10.29\tablesd{4.53}$ & $59.38\tablesd{2.82}$ & $45.05\tablesd{1.63}$ & $64.71\tablesd{3.52}$ & $50.65\tablesd{1.63}$ & $71.88\tablesd{2.03}$ & $62.24\tablesd{3.13}$ \\
w/o future targets & $29.69\tablesd{1.95}$ & $13.28\tablesd{1.79}$ & $60.68\tablesd{1.58}$ & $46.09\tablesd{2.03}$ & $65.23\tablesd{3.20}$ & $53.91\tablesd{1.17}$ & $72.66\tablesd{2.34}$ & $62.76\tablesd{1.37}$ \\
w/o base-command input & \secondrank $32.94\tablesd{1.13}$ & \thirdrank $16.15\tablesd{1.63}$ & \secondrank $63.41\tablesd{0.81}$ & \secondrank $50.91\tablesd{3.41}$ & \secondrank $70.83\tablesd{2.96}$ & \secondrank $58.33\tablesd{1.58}$ & \secondrank $78.12\tablesd{3.20}$ & \thirdrank $69.14\tablesd{3.91}$ \\
Fixed maximum perturbation & $31.51\tablesd{4.30}$ & $15.62\tablesd{4.35}$ & $61.46\tablesd{1.48}$ & $48.57\tablesd{2.29}$ & \thirdrank $69.79\tablesd{2.15}$ & $55.08\tablesd{3.73}$ & $76.69\tablesd{2.15}$ & $66.54\tablesd{0.60}$ \\
IK base commands & \thirdrank $32.68\tablesd{1.97}$ & \secondrank $17.06\tablesd{2.00}$ & \thirdrank $62.63\tablesd{3.79}$ & \thirdrank $49.22\tablesd{3.77}$ & $67.45\tablesd{3.16}$ & \thirdrank $56.64\tablesd{2.56}$ & \thirdrank $77.99\tablesd{2.00}$ & \secondrank $69.79\tablesd{3.16}$ \\
\bottomrule
\end{tabular*}
\end{table*}

%% file: sec/main/tables/task_expansion.tex
\begin{table*}[!t]
\centering
\caption{Motion coverage and control augmentation improve zero-shot retargeting at 100k training updates.
Adaptation uses 10k shared target-set updates.
Values are three-seed mean $\pm$ sample SD.
SR and HCR are percentages, while $\mathrm{Pos}_{\mathrm{all}}$ and $\mathrm{Rot}_{\mathrm{all}}$ include failures and use cm and rad.
Greens mark the top three column means, with ties sharing a rank.}
\vspace{-2mm}
\label{tab:expansion-evidence}
\footnotesize
\setlength{\tabcolsep}{2pt}
\begin{tabular*}{\linewidth}{@{\extracolsep{\fill}}lcccccccc@{}}
\toprule
 & \multicolumn{4}{c}{Zero-shot} & \multicolumn{4}{c}{Adapted 10k} \\
\cmidrule(lr){2-5}\cmidrule(lr){6-9}
Variant & SR $\uparrow$ & HCR $\uparrow$ & $\mathrm{Pos}_{\mathrm{all}}$ $\downarrow$ & $\mathrm{Rot}_{\mathrm{all}}$ $\downarrow$ & SR $\uparrow$ & HCR $\uparrow$ & $\mathrm{Pos}_{\mathrm{all}}$ $\downarrow$ & $\mathrm{Rot}_{\mathrm{all}}$ $\downarrow$ \\
\midrule
Stage~2 & \firstrank $56.12\tablesd{3.13}$ & \firstrank $39.32\tablesd{2.88}$ & \firstrank $10.38\tablesd{0.49}$ & \firstrank $0.630\tablesd{0.017}$ & \firstrank $81.38\tablesd{1.76}$ & \firstrank $72.53\tablesd{1.19}$ & \firstrank $3.89\tablesd{0.33}$ & \firstrank $0.280\tablesd{0.013}$ \\
w/o task expansion & $40.62\tablesd{0.78}$ & $23.44\tablesd{2.38}$ & $13.44\tablesd{0.79}$ & $0.803\tablesd{0.025}$ & $77.99\tablesd{1.93}$ & $68.62\tablesd{1.76}$ & $5.00\tablesd{0.62}$ & $0.319\tablesd{0.018}$ \\
All candidates & \thirdrank $52.21\tablesd{2.29}$ & \secondrank $36.20\tablesd{0.98}$ & \thirdrank $11.63\tablesd{0.47}$ & \thirdrank $0.665\tablesd{0.028}$ & $78.39\tablesd{1.63}$ & $70.18\tablesd{3.16}$ & $4.92\tablesd{0.73}$ & $0.323\tablesd{0.033}$ \\
Random failure selection & $51.56\tablesd{3.85}$ & $35.03\tablesd{1.76}$ & $12.16\tablesd{0.65}$ & \secondrank $0.661\tablesd{0.043}$ & \secondrank $79.56\tablesd{2.15}$ & \secondrank $70.96\tablesd{1.58}$ & $4.87\tablesd{0.11}$ & \thirdrank $0.309\tablesd{0.019}$ \\
w/o expansion augmentation & $35.29\tablesd{0.98}$ & $19.40\tablesd{1.48}$ & $13.19\tablesd{0.80}$ & $0.871\tablesd{0.020}$ & $79.17\tablesd{1.58}$ & $68.75\tablesd{2.82}$ & \secondrank $4.75\tablesd{0.46}$ & $0.325\tablesd{0.022}$ \\
Full-pool from scratch & \secondrank $52.60\tablesd{2.00}$ & \thirdrank $35.42\tablesd{1.37}$ & \secondrank $11.05\tablesd{0.90}$ & $0.692\tablesd{0.030}$ & \thirdrank $79.43\tablesd{3.50}$ & \thirdrank $70.44\tablesd{0.60}$ & \thirdrank $4.77\tablesd{0.40}$ & \secondrank $0.299\tablesd{0.037}$ \\

\bottomrule
\end{tabular*}
\end{table*}

%% file: sec/main/figures/method_comparison.tex
\begin{figure*}[!t]
  \centering
  \includegraphics{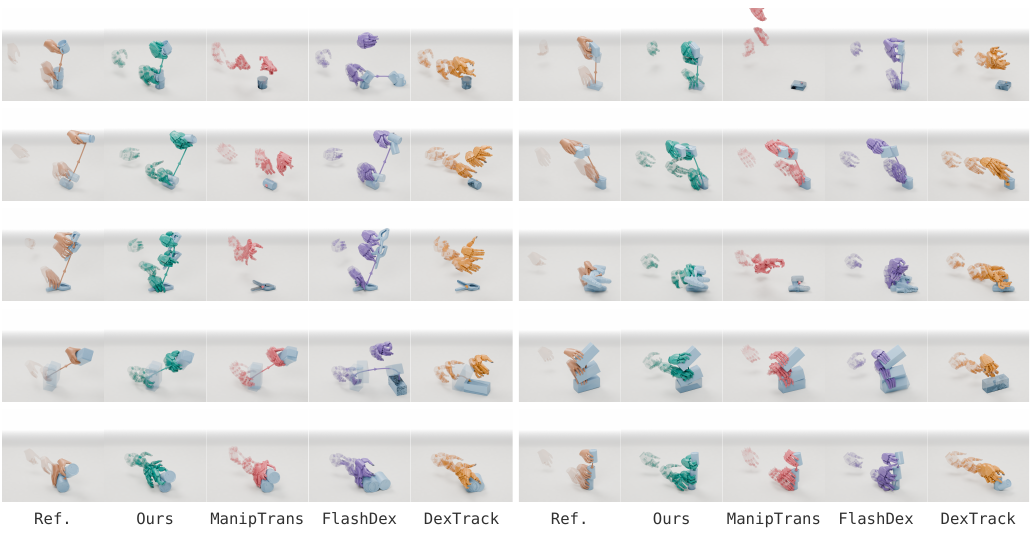}
  \vspace{-3mm}
  \caption{Retargeting ten reference motions with \sysname and baseline methods.
  Overlaid poses show the object motion and hand configuration over time.
  Ours denotes zero-shot \sysname.
FlashDex is short for FlashDexRetarget.
  ManipTrans fits a Shadow policy to each trajectory, while the other methods execute shared Sharpa policies without target fitting.}
  \label{fig:qualitative-comparison}
\end{figure*}

%% file: sec/main/implementation.tex
\section{Implementation Details}
\label{sec:implementation}

We train with PPO in MuJoCo-Warp using position servos at a 100\,Hz control and physics rate.
Both stages resample references and base commands at time scales $\{0.5,1,2\}$ and use correlated control perturbations with $\rho=0.9$.
We do not randomize mass, friction, inertia, or external forces.
Zero-shot evaluation uses original-speed references, current observations, and mean residual actions.
Network, optimizer, residual-scale, and termination settings are detailed in the supplement.

%% file: sec/main/experiments.tex
\section{Experiments}
\label{sec:experiments}

\subsection{Experimental Setup}
\label{sec:experimental-setup}

\paragraph{Data.}
Training uses 192 seed trajectories with successful SPIDER controls and 473 expansion candidates from DexYCB~\citep{chao2021dexycb} and OAKINK2~\citep{zhan2024oakink2}.
The evaluation benchmark contains 256 cases, comprising 138 with seen objects and 118 with unseen objects.
The latter include 55 cases from the training datasets and 63 from HO-Cap~\citep{wang2025hocap} and TACO~\citep{liu2024taco}.
Seen objects are assets encountered in the training pools.
All evaluated trajectories are excluded from Stage~1, Stage~2, and configuration selection.

\paragraph{Methods and evaluation settings.}
We compare IK-only, SPIDER~\citep{pan2025spider}, ManipTrans~\citep{li2025maniptrans}, DexTrack~\citep{liu2025dextrack}, and FlashDexRetarget~\citep{flashdexretarget26}.
SPIDER optimizes controls per trajectory, and ManipTrans trains a trajectory-specific residual policy on top of a pretrained hand-motion imitator.
Table~\ref{tab:retargeting-comparison} evaluates the shared policies of DexTrack and FlashDexRetarget after full-set training, without target fitting.
We evaluate \sysname with IK commands before adaptation, after shared target-set adaptation up to 10k updates, and after independent per-trajectory adaptation.
ManipTrans uses Shadow in PhysX, and \sysname uses Sharpa in MuJoCo.

\paragraph{Training and ablations.}
After 50k updates in Stage~1, Stage~2 adds five expansion rounds of 10k updates each.
Both stages use 25,920 parallel environments and 24 steps per update on a single RTX 4090.
Full-pool training starts from scratch on all 665 training trajectories with the same total update and rollout budgets.
Adaptation restores the policy and normalization state, resets the optimizer, and uses unperturbed IK commands with original-speed references.
Shared-policy adaptation runs with 8,192 environments and 24 steps per update.
We report means and sample standard deviations over three seeds for \sysname on Sharpa and its ablations.

\paragraph{Metrics.}
Success rate SR measures object tracking under the mean position and rotation error limits of $0.10$\,m and $0.50$\,rad in Equation~\ref{eq:success-oracle}.
Strict-SR uses $0.05$\,m and $0.30$\,rad.
Both require finite, valid records covering at least 99\% of the active reference interval, excluding terminal hold.
Horizon completion rate HCR measures completion without an earlier termination signal.
Evaluation continues after a termination signal without resetting, so a rollout can satisfy the mean-error criterion while failing HCR.
We report errors over successful rollouts in Table~\ref{tab:retargeting-comparison} as $\mathrm{Pos}_{\mathrm{succ}}$ and $\mathrm{Rot}_{\mathrm{succ}}$, and over all finite records in Table~\ref{tab:expansion-evidence} as $\mathrm{Pos}_{\mathrm{all}}$ and $\mathrm{Rot}_{\mathrm{all}}$.

\input{sec/main/figures/embodiments}

\input{sec/main/figures/adaptation}

\subsection{Zero-Shot Retargeting on New Trajectories}
\label{sec:exp-zero-shot}

Without target-set adaptation, \sysname achieves the highest mean success and horizon completion rates among the compared methods.
Its zero-shot SR is $56.12\pm3.13\%$ and HCR is $39.32\pm2.88\%$, exceeding SPIDER by $6.25$ and $24.22$ percentage points, respectively.
Compared with ManipTrans, the gains are $4.40$ SR and $9.28$ HCR points.
Figure~\ref{fig:qualitative-comparison} shows the methods executing ten reference motions.

Generalization is stronger for new motions involving familiar objects.
Zero-shot SR reaches $81.88\pm3.16\%$ on seen objects and $25.99\pm3.53\%$ on unseen objects.
The unseen-object comparison favors SPIDER in SR and \sysname in HCR, showing that the overall ranking does not hold uniformly across object groups.
The supplement reports SR and HCR for each object group.

\subsection{Control Augmentation and Policy Inputs}
\label{sec:exp-ablations}

Control augmentation produces the largest zero-shot gain among the Stage~1 components in Table~\ref{tab:training-evidence}.
It raises SR from $12.63\%$ to $34.77\%$, a paired gain of $22.14\pm2.00$ percentage points, and improves SR and HCR at every adaptation budget in all three seeds.
Gradually increasing perturbations also outperforms a fixed maximum scale before adaptation and after 10k updates, with paired 10k gains of $4.04\pm3.41$ SR and $5.86\pm2.95$ HCR points.

IK commands with control augmentation also support Stage~1 training, although optimized commands yield modest gains before and after adaptation in Table~\ref{tab:training-evidence}.

Object geometry and upcoming motion provide complementary information for choosing residual commands.
Removing either feature group reduces SR and HCR in zero-shot execution and at every adaptation budget in all three seeds.
Their paired SR gains at 10k are $8.85\pm3.25$ and $8.07\pm3.71$ percentage points, respectively.
Geometry features describe the hand's spatial relation to the object, while future targets describe the motion the policy must prepare to track.
Base-command input provides smaller gains before and after adaptation.
The supplement describes the ablated features and results at intermediate adaptation budgets.

\subsection{Motion Coverage and Task Selection}
\label{sec:exp-flywheel}

Expanding motion coverage improves zero-shot performance beyond continued training on the seed trajectories.
At the same total budget, expansion yields paired gains of $15.49\pm2.77$ SR and $15.89\pm3.28$ HCR points.
Control augmentation remains important during expansion: removing it reduces zero-shot SR to $35.29\pm0.98\%$.
After 10k adaptation updates, this SR difference shrinks to $2.21\pm1.37$ points, indicating that augmentation contributes most clearly to performance before target-specific training.

The choice of candidate selection has a smaller effect than expanding motion coverage.
The selection rule improves zero-shot SR over adding all candidates and random failure selection by $3.91$ and $4.56$ points, respectively.
Full-pool training reaches $52.60\pm2.00\%$ without the two-stage schedule and $79.43\pm3.50\%$ after 10k adaptation updates, compared with $81.38\pm1.76\%$ for \sysname.
Under the stricter success criterion, the gains from augmentation and expansion persist, while the advantage over adding all candidates reverses.
The evidence therefore supports control augmentation and broader coverage more consistently than a particular selection rule.
The supplement examines threshold sensitivity and additional ablations.

\input{sec/main/tables/efficiency}
\input{sec/main/figures/bimanual}
\input{sec/main/tables/embodiments}

\subsection{Adaptation and Computational Cost}
\label{sec:exp-amortization}

Shared target-set adaptation raises SR to $81.38\pm1.76\%$ and HCR to $72.53\pm1.19\%$ after 10k updates.
On unseen objects, SR increases from $25.99\pm3.53\%$ to $70.90\pm2.72\%$.

Target-set adaptation also reduces the performance differences caused by training choices.
In Figure~\ref{fig:adaptation-comparison}a, SR gaps over training without expansion and without expansion-stage augmentation shrink from $15.49$ and $20.83$ to $1.82$ and $1.56$ points after 4k updates.
Thus, motion coverage and control augmentation provide a better zero-shot starting point, while optimization on the target set can recover much of the difference.

After 1k adaptation updates on a single RTX 4090, \sysname reaches $69.53\pm2.03\%$ SR and $53.52\pm2.44\%$ HCR in $16.62\pm0.11$ minutes.
Training time in Table~\ref{tab:computational-cost} covers Stage~1 and Stage~2, including initialization and checkpoint saving but excluding evaluation and upstream control generation.
On one RTX 4090, \sysname executes control and simulation $4.37\times$ as fast as SPIDER, while ManipTrans, DexTrack, and FlashDexRetarget execute faster than \sysname.

In Figure~\ref{fig:adaptation-comparison}b, each method adapts a shared policy from its zero-shot checkpoint on the same 256 targets using 8,192 environments and one RTX 4090.
FlashDexRetarget receives net training budgets equal to \sysname's reported adaptation times, excluding its initialization and snapshot overhead, and both methods use the same unassisted evaluation protocol.
Its SR initially falls from $41.28\%$ to $26.30\%$ and recovers to $41.67\%$ at $150.45$ minutes, while Strict-SR and HCR remain below their zero-shot means.
FlashDexRetarget's replay-based FlashSAC training uses a high-capacity critic~\citep{flashdexretarget26}, so restarting with a new optimizer and an empty buffer filled by random actions may disrupt learned value estimates and early policy updates.
The supplement reports both assistance variants and full timing.

We also adapt the zero-shot policy separately to each of the 256 targets using 512 environments on one RTX 4090.
Update zero is evaluated independently before adapting each trajectory.
In Figure~\ref{fig:adaptation-comparison}c, unseen-object SR initially decreases but exceeds its initial value in all three seeds after 100 updates, taking 69.3 seconds per trajectory on average.
Mean unseen-object SR rises from $28.25\%$ to $34.18\%$ at this point and reaches $54.52\%$ after 500 updates in 3.9 minutes.
At 1,000 updates and 7.3 minutes, unseen-object SR reaches $60.45\%$ and HCR increases from $9.89\%$ to $46.89\%$, with HCR gaining more than SR after 500 updates.
Across all targets, SR and HCR rise from $56.51\%$ and $39.19\%$ to $74.74\%$ and $66.02\%$ after 1,000 updates.
These results support refining an individual reference within minutes, including when its object was absent from training.

\subsection{Applicability to Other Hands}
\label{sec:exp-embodiments}

The training procedure also applies to Allegro, Inspire, Shadow, and XHand with one independently trained policy per hand.
Table~\ref{tab:additional-hands} reports their seed-0 results on the same 256 cases, and Figure~\ref{fig:qualitative-embodiments} shows four motions across these hands and Sharpa.
Zero-shot SR ranges from $44.92\%$ to $50.39\%$.
Adaptation to 10k updates raises SR to $70.70\%$ to $81.64\%$, with HCR from $63.67\%$ to $74.22\%$.

\paragraph{Bimanual application.}
Figure~\ref{fig:qualitative-bimanual} shows four bimanual examples from HO-Cap~\citep{wang2025hocap} and TACO~\citep{liu2024taco}.
The single-hand policy controls both hands without adaptation, using mirrored control for the left hand.

%% file: sec/main/figures/embodiments.tex
\begin{figure*}[!t]
  \centering
  \includegraphics[width=\linewidth]{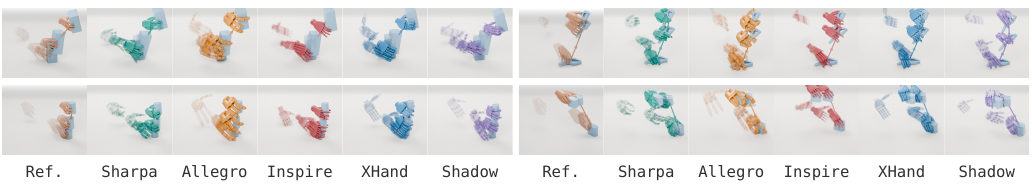}
  \vspace{-5mm}
  \caption{The training procedure supports retargeting with Sharpa, Allegro, Inspire, XHand, and Shadow.
  Independently trained policies execute four motions without target-specific updates.
  For each motion, human reference poses appear beside overlaid hand and object poses from the robot rollout.}
  \label{fig:qualitative-embodiments}
\end{figure*}

%% file: sec/main/figures/adaptation.tex
\begin{figure*}[!t]
  \centering
  \includegraphics[width=\textwidth]{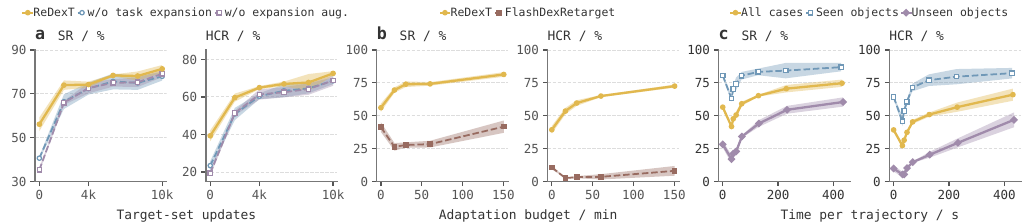}
  \vspace{-5mm}
  \caption{a: Adaptation narrows the gaps caused by training choices.
  b: \sysname improves with adaptation, while unassisted FlashDexRetarget initially declines and then recovers.
  c: Single-trajectory adaptation improves execution within minutes, especially on objects unseen during training.
  Seen and unseen refer to object presence or absence in the training pools.
  FlashDexRetarget budgets exclude initialization and snapshot overhead.
  Time in c includes initialization and saving, excluding evaluation and IK generation.
  Lines and bands show three-seed means and sample SD on 256 cases in all panels.}
  \label{fig:adaptation-comparison}
  \label{fig:q2-adaptation}
  \label{fig:flashdex-adaptation}
\end{figure*}

%% file: sec/main/tables/efficiency.tex
\begin{table}[!t]
\centering
\caption{Training, target fitting, and execution costs.
Measured values show mean and sample SD.
\sysname training and execution use a single RTX 4090.
Execution includes control and simulation per reference frame.
The FlashDexRetarget row reports zero-shot execution.
$*$ Reported training cost~\citep{li2025maniptrans}.}
\vspace{-3mm}
\label{tab:computational-cost}
\footnotesize
\setlength{\tabcolsep}{2pt}
\begin{tabular*}{\linewidth}{@{\extracolsep{\fill}}lccc@{}}
\toprule
Method & \shortstack{Training\\GPU h} & \shortstack{Fit\\min} & \shortstack{Core exec.\\ms/frame} \\
\midrule
IK-only & 0 & 0 & $0.525$ \\
SPIDER & 0 & $151.81\tablesd{1.58}$ & $101.43\tablesd{2.65}$ \\
ManipTrans & $\approx36^{*}$ & $8470.87\tablesd{75.82}$ & $22.33\tablesd{0.34}$ \\
DexTrack & $28.42\tablesd{0.23}$ & 0 & $19.46\tablesd{0.33}$ \\
FlashDexRetarget & $33.19\tablesd{0.11}$ & 0 & $3.35\tablesd{0.05}$ \\
\midrule
\sysname Zero-shot & $109.32\tablesd{4.55}$ & 0 & $23.23\tablesd{0.06}$ \\
\bottomrule
\end{tabular*}
\end{table}

%% file: sec/main/figures/bimanual.tex
\begin{figure}[!t]
  \centering
  \includegraphics[width=\linewidth]{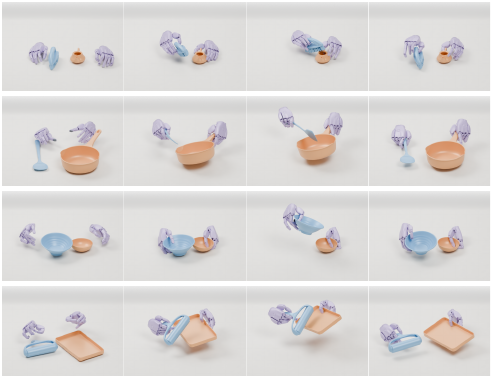}
  \vspace{-3mm}
  \caption{The single-hand policy executes four bimanual reference motions without target-specific updates, using mirrored control for the left hand.
  Frames in each row are arranged in chronological order from left to right.}
  \label{fig:qualitative-bimanual}
\end{figure}

%% file: sec/main/tables/embodiments.tex
\begin{table}[!t]
\centering
\caption{Retargeting with independently trained policies for four additional robot hands on the 256 benchmark cases.
For each hand, seed 0 is evaluated zero-shot and after 10k adaptation updates on the same targets.
All rates are percentages.}
\vspace{-3mm}
\label{tab:additional-hands}
\footnotesize
\setlength{\tabcolsep}{2pt}
\begin{tabular*}{\linewidth}{@{\extracolsep{\fill}}lcccccc@{}}
\toprule
& \multicolumn{3}{c}{Zero-shot} & \multicolumn{3}{c@{}}{Adapted 10k} \\
\cmidrule(lr){2-4}\cmidrule(l){5-7}
Hand & SR & Strict-SR & HCR & SR & Strict-SR & HCR \\
\midrule
Allegro & $50.39$ & $46.09$ & $38.67$ & $80.86$ & $78.12$ & $74.22$ \\
Inspire & $44.92$ & $36.72$ & $26.95$ & $70.70$ & $69.14$ & $63.67$ \\
Shadow & $45.31$ & $38.28$ & $29.69$ & $79.30$ & $76.17$ & $68.36$ \\
XHand & $50.00$ & $40.62$ & $34.38$ & $81.64$ & $80.47$ & $74.22$ \\
\bottomrule
\end{tabular*}
\end{table}

%% file: sec/main/conclusion.tex
\section{Conclusion}

We presented \sysname, a shared residual policy for dexterous motion retargeting.
Control augmentation and broader motion coverage improve zero-shot execution of new trajectories with IK-generated commands.
These training choices provide the clearest gains in our ablations, while candidate selection has a smaller effect.
On 256 benchmark cases, zero-shot \sysname achieves $56.12\%$ success and $39.32\%$ horizon completion.
Adapting the shared policy on these targets for 10k updates raises the two rates to $81.38\%$ and $72.53\%$, respectively.
Single-trajectory adaptation further improves tracking within minutes, including for objects absent from training.
Separately trained policies extend the procedure to four additional robot hands.

\paragraph{Limitations and future work.}
The scale and diversity of the available motion data limit generalization, with substantially lower zero-shot success on unseen objects.
Our evaluation uses simulation states and supplied motion references, and each robot hand requires its own training.
Future work will investigate larger shared residual policies with broader object and motion coverage, and coordinated bimanual control beyond applying a single-hand policy to each hand.

%% file: sec/main/llm_statement.tex
\section*{LLM Usage Statement}

OpenAI Codex assisted with polishing the main paper and supplementary text, literature searches, and LaTeX formatting.
It also assisted with scripts for checking results, plotting, and figure layout.
The authors reviewed and revised the assisted material and take responsibility for the final submission.

%% file: sec/supp/implementation.tex
\section{Implementation Details}
\label{sec:appendix-method}

\input{sec/supp/tables/ppo_settings}

\subsection{Base Commands and Simulation}
\label{app:ik-control}
\label{app:control-parameterization}
SPIDER computes the IK-generated base commands offline by fitting demonstrated palm poses and fingertips with soft constraints.
Collisions and actuation are disabled during this kinematic fit.
After solving the first frame from multiple initializations, each later frame warm-starts from the preceding solution.
Targets are joint-clamped, smoothed over three frames, interpolated to the simulation step, and held at the final frame.
Optional finger opening before contact uses the reference contact onset.

For actuator $j$, the residual scale in Equation~\ref*{eq:residual-control} of the main paper is
\begin{equation}
D_{jj}=(u_{\max,j}-u_{\min,j})c_j,
\quad
c_j=\begin{cases}
0.005 & \text{wrist translation},\\
0.10 & \text{wrist rotation},\\
1.0 & \text{finger joints}.
\end{cases}
\label{eq:action-scale}
\end{equation}
The Sharpa hand has six floating-wrist controls and 22 finger controls.
Wrist ranges are $\pm5$\,m and $\pm6.2$\,rad, while finger ranges follow joint limits.
Position servos use gains of 1,000 for the wrist and 300 for fingers, with damping ratio one, joint damping of 100 and zero, respectively, and armature one.
No extra actuator force or torque limits apply.

We use MuJoCo 3.7.0, MuJoCo-Warp 3.7.0.1, and Warp 1.12.1, with one physics step per action.
The \texttt{implicitfast} integrator and Newton solver use 20 solver and 50 line-search iterations.
Explicit contact friction is $(1,1,0.1,0,0)$.
Thumb and index contacts use four contact dimensions, compared with three for other contacts.
Contact parameters are \texttt{solref} $=(0.02,1)$ and \texttt{solimp} $=(0.9,0.95,0.001,0.5,2)$, with zero margin.
Hand-table collisions are disabled.
The Sharpa Wave asset retains its hand inertial parameters.
For objects, mass and inertia are computed from saved convex collision meshes at density 1,000\,kg/m$^3$ and unit scale.

\subsection{Observation and Reward Construction}
\label{app:observations}
\label{app:reward-termination}
\input{sec/supp/tables/observations}

Table~\ref{tab:observation-groups} groups the actor and critic inputs.
World-position features subtract the commanded wrist translation, leaving the world axes, rotations, and velocities unchanged.
Body poses use wrist coordinates, while target fingertips use the target-wrist frame.
Proximity features contain wrist-frame offsets from robot-body origins, simulated fingertip surfaces, and target fingertips to five nearest points on a 500-point object surface.
Simulated fingertips use 16 cached surface samples per finger before selecting nearest pairs.
During training, only the actor input is delayed, while control composition and critic inputs use current values.

The future token repeats the terminal target beyond the reference horizon.
For future object and wrist positions, offsets from the current reference position are rotated into the respective current reference frame.
Relative rotations multiply the inverse current reference quaternion by the future quaternion.
Fingertips are expressed in each target-wrist frame and differenced from the current reference frame.
Quaternions use $wxyz$ order, with adjacent signs chosen to make their dot product nonnegative.
We apply the orthonormal DCT-II along time and flatten coefficients zero through seven into the token.

Equation~\ref*{eq:reward} of the main paper defines the tracking, progress, and action terms.
Progress is $s_t=t/\max(L_i-1,1)$, where $L_i$ includes frame zero but excludes terminal hold and padding, with $t=1$ after the first physics step.
It continues beyond one during terminal hold, when the target pose stays fixed.
For fingertip $f$, let $d^R_f$ be the distance from its simulated site to the sampled current object surface and $d^H_f$ the reference fingertip distance to the target surface.
With $d_f=|d^R_f-d^H_f|$, the contact term is
\begin{equation}
\begin{split}
r^{\mathrm{contact}}={}&\frac{0.5}{F}\sum_{f=1}^F g(d_f)\\
&-\frac{0.5}{F}\sum_{f=1}^F\mathbf{1}[d^H_f<0.01\ \wedge\ d^R_f>0.015],
\end{split}
\label{eq:contact-reward}
\end{equation}
where $F$ is the number of fingertips, distances are in meters, and
\begin{equation}
g(d)=\frac{\exp[-10\operatorname{clip}(d,0,0.05)]-\exp(-0.5)}{1-\exp(-0.5)}.
\end{equation}
A training episode ends at the control horizon including terminal hold, on non-finite states, or when post-step object error exceeds $0.10$\,m or $0.50$\,rad.
PPO treats error-threshold failures as terminal and horizon completion as a time-limit truncation with value bootstrapping.

\subsection{Optimization and Perturbation Curriculum}
\label{app:optimization}
The actor and critic are separate MLPs with hidden widths 512, 512, and 256, ELU activations, and online input normalization.
We use Adam for PPO updates with the settings in Table~\ref{tab:ppo-configuration}.

The default curriculum starts at $\alpha=1$ and decreases by $0.2$ to zero, with $c(\alpha)=1-\alpha$ and $\bm n_0=\bm0$ in Equation~\ref*{eq:base-noise} of the main paper.
The variants without control augmentation and with fixed maximum perturbation use $c=0$ and $c=1$, respectively.
Time scaling jointly resamples references and base commands, scales durations, and divides reference velocities by the time scale.

The schedule uses a 10,000-update initial warm-up, a 1,500-update stage warm-up, and checks every 500 updates.
Return estimates average up to 50 completed episodes per trajectory/time-scale pair, weight pairs equally, and assign zero to empty buffers.
Returns are undiscounted and not normalized by episode length.
Over the latest 1,000 update-level estimates, let $\mu$, $\sigma$, and $b$ be the mean, population SD, and least-squares slope, with $\mu_1$ and $\mu_2$ the half-window means.
Advancement requires a complete finite window with $\mu\geq1$, relative slope $1000b/\max(|\mu|,1)\in[-0.1,0.01]$, relative variation $\sigma/\max(|\mu|,1)\leq0.01$, and decline $\max(\mu_1-\mu_2,0)/\max(|\mu_1|,1)\leq0.10$.
After 2,000 trial updates, a relative slope below $-0.1$ restores the preceding policy and optimizer anchor and retries midway between successful and failed noise levels.
The failed boundary is used once to bisect the next advance.
Expansion rounds inherit curriculum difficulty but restart stage counters and return statistics.

\subsection{Candidate Selection}
\label{app:flywheel}
For the selector in main-paper Equation~\ref*{eq:flywheel}, the score for failed candidate $i$ is
\begin{equation}
d_i=\max\left(\frac{\bar e_{p,i}}{0.10\,\mathrm{m}},\frac{\bar e_{R,i}}{0.50\,\mathrm{rad}}\right)
\label{eq:frontier-distance}
\end{equation}
Selection takes up to 64 failures with the lowest score.
The success-only variant uses no failures, and \emph{Random failure selection} samples the same capped number without replacement.
Each round carries over the optimizer along with the policy and curriculum state.

%% file: sec/supp/tables/ppo_settings.tex
\begin{table*}[!ht]
\caption{PPO settings for shared-policy training.}
\label{tab:ppo-configuration}
\centering
\small
\setlength{\tabcolsep}{7pt}
\renewcommand{\arraystretch}{1.08}
\begin{tabular}{@{}lc@{\hspace{2em}}lc@{}}
\toprule
\multicolumn{2}{c}{Rollout and objective}
& \multicolumn{2}{c}{Optimization} \\
\cmidrule(lr){1-2}\cmidrule(lr){3-4}
Parameter & Value & Parameter & Value \\
\midrule
Steps/environment & $24$ & Learning rate & $10^{-3}$ \\
Discount $\gamma$ & $0.99$ & PPO epochs / minibatches & $5$ / $4$ \\
GAE $\lambda$ & $0.95$ & Clip ratio & $0.2$ \\
Value coefficient & $1.0$ & Gradient norm & $1.0$ \\
Entropy coefficient & $0.002$ & Target KL & $0.01$ \\
Initial policy std. & $0.3$ & LR schedule & adaptive \\
\bottomrule
\end{tabular}
\end{table*}

%% file: sec/supp/tables/observations.tex
\begin{table}[t]
\caption{Inputs to the actor and critic.}
\label{tab:observation-groups}
\centering
\small
\setlength{\tabcolsep}{4pt}
\renewcommand{\arraystretch}{1.08}
\begin{tabularx}{\columnwidth}{@{}>{\raggedright\arraybackslash}Xcc@{}}
\toprule
Input group & Actor & Critic \\
\midrule
Hand joint positions and velocities & Yes & Yes \\
\leavevmode{}Object and wrist poses, reference poses, tracking errors, and object velocity & Yes & Yes \\
Body poses, current and target object-in-wrist poses and their errors, and target fingertips & Yes & Yes \\
Object-surface proximity and object scale & Yes & Yes \\
Active base command & Yes & Yes \\
Future-reference token & Yes & Yes \\
Normalized trajectory phase & No & Yes \\
Object mass and diagonal inertia & No & Yes \\
\bottomrule
\end{tabularx}
\end{table}

%% file: sec/supp/evaluation.tex
\section{Evaluation Details}
\label{app:data}

\subsection{Data and Scoring}
\label{app:data-construction}
\label{app:evaluation}
The benchmark comprises 138 seen-object cases, 55 original-source unseen cases, and 63 additional-source unseen cases.
Scoring counts each listed case separately, and shared target-set adaptation assigns 32 environments per case.
Exposure refers to converted assets, so a mirrored version of a seen source object can remain unseen.

Training references require finite positions and at least $0.05$\,m object displacement.
Source controls must avoid object falls exceeding $0.01$\,m over a 100-frame screening interval, and Stage~1 controls must additionally pass the mean-error success criterion.
Test membership is fixed independently of the policies' outcomes.
Left-to-right conversion reflects positions across $y=0$, maps $wxyz$ quaternions to $(w,-x,y,-z)$, and reverses mesh winding.

Saved post-physics states are aligned to reference targets at the same time.
\sysname evaluation continues after a termination signal without resetting.
SR and Strict-SR require valid, finite records covering at least 99\% of the active reference interval, excluding terminal hold.
Let $T_i$ be the active reference length, $N_i$ the number of saved frames, and $\ell_i$ the steps through the first termination signal, or recorded length if no signal occurs.
Then
\begin{equation}
H_i=\mathbf 1[\ell_i\geq T_i\ \wedge\ N_i\geq T_i].
\label{eq:horizon-completion}
\end{equation}
A first signal at the last active step counts as completion.
SR and HCR retain failed and unavailable cases in their denominators.
A case counts as a joint success only if it satisfies both conditions.
Main-paper Table~\ref*{tab:retargeting-comparison} averages errors over SR-successful rollouts within each seed.
Table~\ref*{tab:expansion-evidence} averages recorded finite errors, including those from failed rollouts.
All 256 \sysname benchmark cases have finite records.

\subsection{Seeds and Baseline Protocols}
\label{app:seed-statistics}
\label{app:baseline-protocol}
Metrics are aggregated within each training seed before computing the mean and sample SD with variance denominator $n-1$.
All component variants use seeds 0, 1, and 2, and paired differences are calculated within the same seeds.
All \sysname training and adaptation runs, including the ablations, use a single RTX 4090.
We use 25,920 parallel environments in Stages~1 and~2, 8,192 for shared target-set adaptation, and 512 for single-trajectory adaptation.
The variant without observation delay uses one frame of history in Stage~1 and adaptation.
Stage~2 ablations that continue from Stage~1 share its checkpoint within each seed.
Random failure selection aligns sampling seeds by round.

IK uses a single run on the 138, 55, and 63 listed cases.
SPIDER and FlashDexRetarget report three-seed means and sample SDs on the same 256-case list.
Subgroup error SDs measure variation across trajectories only.

On original-source trajectories, DexTrack and ManipTrans score SR against the Sharpa kinematic object reference and HCR against the MANO reference.
Both metrics use a common reference on additional-source trajectories.

\paragraph{DexTrack.}
DexTrack trains a shared Sharpa policy on all 665 training trajectories, excluding test trajectories, in Isaac Gym/PhysX.
We evaluate the final 20,000-epoch checkpoints for training seeds 43, 44, and 45 without target fitting or evaluation-based checkpoint selection.
We execute the 256 trajectories once per seed with evaluation seed zero.
The SR and HCR denominators retain all 256 listed cases.
Position and rotation errors in the main comparison average only SR-successful trajectories.
Summaries over all trajectories retain uncapped position errors recovered from saved poses.
For HCR, we reconstruct termination from the first object-error violation above $0.10$\,m or $0.50$\,rad or numerical failure and require final-frame coverage.
We record native termination signals separately.
DexTrack's per-seed training cost in main-paper Table~\ref*{tab:computational-cost} includes initialization and checkpoint saves on one RTX 4090.

\paragraph{ManipTrans.}
\label{app:maniptrans}
ManipTrans trains a trajectory-specific residual policy on top of a pretrained hand-motion imitator using Shadow in Isaac Gym/PhysX.
Seeds 42, 43, and 44 each use the 256-case benchmark, with three retargeting failures retained in the denominator.
Training uses 4,096 environments, a learning rate of $2\times10^{-4}$, and action smoothing of $0.4$.
Early stopping checks the reward trend from epoch 100 onward, and evaluation uses the best-reward checkpoint.
Each model has ten deterministic parallel replays with evaluation seed zero, averaged within its training seed.
Hand-table collision is disabled, while hand-object and object-table collision remain enabled.
Benchmark meshes use unit scale and the adapter's default mass rule.

SR and HCR use 2,560 replay slots for the listed cases per seed, including 30 unavailable slots.
Main-table continuous errors average successful replays for the listed cases by combining the ten replays within each training seed.
For HCR, we use the first object-error violation as the termination signal and check final-frame coverage.
The different references, hands, and simulators limit a controlled algorithm comparison.

\subsection{Training Variants and Adaptation}
\label{app:task-specific-rl}
The \emph{Full-pool from scratch} variant uses random initialization and IK-generated commands on all 665 training trajectories from its first update.
Architecture, observations, residual range, perturbation curriculum, time scaling, and total training budget match \sysname.
This variant changes the training schedule as well as task selection.
The variant without task expansion trains on the original 192 tasks for five further rounds, and \emph{All candidates} adds every candidate in its first round.
The variant without expansion augmentation starts from \sysname's Stage~1 checkpoint and disables control perturbations only during Stage~2.
Its selected tasks can diverge from the default, changing task exposure as well as noise.

\sysname adaptation restores policy, critic, normalization, and action-distribution state, then resets the optimizer and curriculum counters.
Adaptation retains each variant's observation setup and uses unperturbed IK commands with original-speed references.
Evaluation uses mean actions, current-frame observations, fixed initial states, and surface-sampling and evaluation seeds of zero.

\input{sec/supp/tables/component_endpoints}

\subsection{Component Variants}
\label{app:writing-ablation-details}
\label{app:component-results}
Table~\ref{tab:component-endpoints} extends the Stage~1 comparison in main-paper Table~\ref*{tab:training-evidence}.
\emph{w/o object geometry} removes body, simulated-fingertip, and target-fingertip proximity vectors and object scale, retaining object state, targets, errors, and contact rewards.
\emph{w/o future targets} reduces the window from 16 frames to one and disables DCT, retaining current targets and errors.
\emph{w/o position centering} removes commanded-wrist translation subtraction from world positions while retaining wrist-relative features, rotations, and errors.
\emph{w/o observation delay} changes actor history from three frames to the current frame, leaving critic inputs unchanged.
\emph{w/o base-command input} omits the command vector from the observations and retains the active base command for execution and position centering.

\emph{w/o time scaling} uses original-speed references and their base commands.
\emph{Fixed maximum perturbation} uses $c=1$ from the start.
\emph{Half noise scale} and \emph{Double noise scale} replace the default multiplier $0.50$ by $0.25$ and $1.00$, respectively.
Residual range, temporal correlation, and other curriculum settings remain unchanged.
The multipliers scale Gaussian noise before the final control is clipped.

At 4k and 10k, both metrics favor gradual perturbations over the fixed maximum in all three seeds.

The \emph{IK base commands} variant uses IK-generated commands with control augmentation in Stage~1.
Its Strict-SR is $25.52\pm1.58\%$, $58.33\pm4.07\%$, $63.93\pm1.63\%$, and $75.39\pm1.95\%$ at zero-shot execution and after 2k, 4k, and 10k adaptation updates, respectively.

\input{sec/supp/tables/object_subsets}
\input{sec/supp/tables/hand_config}
\input{sec/supp/tables/flashdex_timing}
\input{sec/supp/tables/hand_subsets}
\input{sec/supp/tables/single_trajectory_adaptation}
\input{sec/supp/figures/adaptation_routes}

\section{Additional Results}
\label{app:additional-results}

\subsection{Adaptation and Object Exposure}
\label{app:adaptation-curves}
\label{app:subgroup-results}
Figure~\ref{fig:adaptation-initializations} compares adaptation from three zero-shot checkpoints.
Shared target-set adaptation yields paired gains over zero-shot execution of $17.84\pm4.58$ SR and $20.31\pm4.50$ HCR points after 2k updates.
From 2k to 4k, HCR increases by $5.34$ points and SR changes by $0.26$ points.
Table~\ref{tab:subgroup-results} breaks down performance by object exposure.

\Needspace{4\baselineskip}
\paragraph{Timing.}
The execution benchmark in main-paper Table~\ref*{tab:computational-cost} times control and simulation per original reference frame on 12 trajectories at batch size one.
It retains failures and excludes loading, export, and scoring.
\sysname's training cost averages two runs, CPU IK timing uses one run, and the other repeated timings use three runs.
The same shared-policy runs reach 2k in $30.49\pm0.45$ minutes, 4k in $60.21\pm0.61$, and 10k in $150.45\pm0.72$.
\input{sec/supp/flashdex_adaptation}
\input{sec/supp/single_trajectory_adaptation}
\input{sec/supp/embodiments}

\Needspace{20\baselineskip}
\input{sec/supp/threshold_sensitivity}

%% file: sec/supp/tables/component_endpoints.tex
\begin{table*}[!t]
\centering
\caption{Additional Stage~1 ablations with 50k training updates and adaptation from each variant's checkpoint.
Main-paper Table~\ref*{tab:training-evidence} gives the reference.
Rates are three-seed means with sample SDs in percent.
Greens mark the three highest distinct column means.}
\label{tab:component-endpoints}
\small
\setlength{\tabcolsep}{3pt}
\begin{tabular*}{\linewidth}{@{\extracolsep{\fill}}lcccccccc@{}}
\toprule
 & \multicolumn{2}{c}{Zero-shot} & \multicolumn{2}{c}{Adapted 2k} & \multicolumn{2}{c}{Adapted 4k} & \multicolumn{2}{c}{Adapted 10k} \\
\cmidrule(lr){2-3}\cmidrule(lr){4-5}\cmidrule(lr){6-7}\cmidrule(l){8-9}
Variant & SR $\uparrow$ & HCR $\uparrow$ & SR $\uparrow$ & HCR $\uparrow$ & SR $\uparrow$ & HCR $\uparrow$ & SR $\uparrow$ & HCR $\uparrow$ \\
\midrule
Stage~1 & \secondrank $34.77\tablesd{2.07}$ & \thirdrank $17.84\tablesd{2.60}$ & \secondrank $66.15\tablesd{2.83}$ & \secondrank $52.86\tablesd{0.81}$ & \secondrank $73.18\tablesd{2.15}$ & \secondrank $60.03\tablesd{0.98}$ & \firstrank $80.73\tablesd{1.37}$ & \firstrank $72.40\tablesd{2.35}$ \\
w/o position centering & \firstrank $35.42\tablesd{0.90}$ & \firstrank $19.53\tablesd{1.56}$ & \thirdrank $66.02\tablesd{0.39}$ & \secondrank $52.86\tablesd{0.90}$ & $68.49\tablesd{2.60}$ & $56.64\tablesd{4.50}$ & $77.21\tablesd{1.19}$ & \thirdrank $67.97\tablesd{5.08}$ \\
w/o observation delay & $30.86\tablesd{3.47}$ & $16.80\tablesd{4.88}$ & $65.10\tablesd{1.26}$ & \thirdrank $50.39\tablesd{1.70}$ & \thirdrank $70.44\tablesd{3.83}$ & \thirdrank $58.46\tablesd{2.00}$ & $76.30\tablesd{0.90}$ & $67.71\tablesd{0.60}$ \\
w/o time scaling & \thirdrank $33.07\tablesd{0.90}$ & \secondrank $18.49\tablesd{0.45}$ & \firstrank $67.84\tablesd{0.45}$ & \firstrank $54.95\tablesd{2.22}$ & \firstrank $73.83\tablesd{1.70}$ & \firstrank $60.94\tablesd{1.17}$ & \secondrank $80.47\tablesd{2.56}$ & \secondrank $70.57\tablesd{1.63}$ \\
Half noise scale & $23.83\tablesd{5.43}$ & $11.33\tablesd{3.05}$ & $65.10\tablesd{3.32}$ & $48.70\tablesd{4.82}$ & $68.62\tablesd{4.63}$ & $55.47\tablesd{5.75}$ & \thirdrank $77.34\tablesd{3.34}$ & $66.15\tablesd{3.28}$ \\
Double noise scale & $29.04\tablesd{0.23}$ & $0.78\tablesd{0.00}$ & $26.82\tablesd{0.60}$ & $1.17\tablesd{0.39}$ & $25.52\tablesd{1.63}$ & $2.34\tablesd{0.68}$ & $28.52\tablesd{5.26}$ & $6.90\tablesd{4.69}$ \\
\bottomrule
\end{tabular*}
\end{table*}

%% file: sec/supp/tables/object_subsets.tex
\begin{table}[!t]
\centering
\caption{Shared target-set adaptation of \sysname on 138 seen and 118 unseen cases.
The unseen group includes 55 original-source and 63 additional-source cases per seed.
Rates are three-seed means with sample SDs in percent.}
\label{tab:subgroup-results}
\small
\setlength{\tabcolsep}{2.5pt}
\begin{tabular*}{\linewidth}{@{\extracolsep{\fill}}lcccc@{}}
\toprule
& \multicolumn{2}{c}{Seen} & \multicolumn{2}{c}{Unseen} \\
\cmidrule(lr){2-3}\cmidrule(l){4-5}
Updates & SR & HCR & SR & HCR \\
\midrule
Zero-shot & $81.88\tablesd{3.16}$ & $64.49\tablesd{3.32}$ & $25.99\tablesd{3.53}$ & $9.89\tablesd{2.45}$ \\
4k & $87.20\tablesd{1.11}$ & $82.37\tablesd{1.82}$ & $59.04\tablesd{4.00}$ & $44.63\tablesd{3.53}$ \\
10k & $90.34\tablesd{1.51}$ & $84.54\tablesd{2.54}$ & $70.90\tablesd{2.72}$ & $58.47\tablesd{0.85}$ \\
\bottomrule
\end{tabular*}
\end{table}

%% file: sec/supp/tables/hand_config.tex
\begin{table}[!t]
  \centering
  \caption{Training data and control coefficients for each hand.
  Act. counts actuators including the floating wrist.
  Union counts trajectories used across both training stages.
  Trans./Rot. are wrist translation/rotation coefficients.}
  \label{tab:embodiment-config}
  \small
  \setlength{\tabcolsep}{2.5pt}
  \begin{tabular*}{\linewidth}{@{\extracolsep{\fill}}lcccccc@{}}
    \toprule
    Hand & Act. & Seed & Candidate & Union & Trans. & Rot. \\
    \midrule
    Sharpa & 28 & 192 & 473 & 665 & 0.005 & 0.1000 \\
    Allegro & 22 & 192 & 761 & 735 & 0.00833 & 0.0414 \\
    Inspire & 18 & 174 & 743 & 673 & 0.025 & 0.0414 \\
    XHand & 18 & 185 & 776 & 743 & 0.005 & 0.0419 \\
    Shadow & 28 & 162 & 785 & 734 & 0.005 & 0.0419 \\
    \bottomrule
  \end{tabular*}
\end{table}

%% file: sec/supp/tables/flashdex_timing.tex
\begin{table}[!t]
\centering
\caption{FlashDexRetarget with and without object assistance during adaptation.
All evaluations are unassisted.
Elapsed times and percentage scores are three-seed means with sample SDs.}
\label{tab:flashdex-timing}
\footnotesize
\setlength{\tabcolsep}{2pt}
\begin{tabular*}{\linewidth}{@{\extracolsep{\fill}}ccccc@{}}
\toprule
Net, min & Elapsed, min & SR & Strict-SR & HCR \\
\midrule
\multicolumn{5}{@{}l}{Unassisted adaptation} \\
16.62 & $50.14\tablesd{0.73}$ & $26.30\tablesd{2.88}$ & $7.55\tablesd{1.58}$ & $2.60\tablesd{0.23}$ \\
30.49 & $64.08\tablesd{0.73}$ & $27.73\tablesd{2.03}$ & $9.51\tablesd{2.35}$ & $3.26\tablesd{0.81}$ \\
60.21 & $93.87\tablesd{0.73}$ & $28.39\tablesd{2.54}$ & $11.85\tablesd{2.22}$ & $3.52\tablesd{2.03}$ \\
150.45 & $184.18\tablesd{0.73}$ & $41.67\tablesd{4.69}$ & $21.09\tablesd{2.73}$ & $8.07\tablesd{3.71}$ \\
\midrule
\multicolumn{5}{@{}l}{Assisted adaptation} \\
16.62 & $49.72\tablesd{0.74}$ & $20.05\tablesd{0.60}$ & $3.65\tablesd{1.19}$ & $0.91\tablesd{0.23}$ \\
30.49 & $63.65\tablesd{0.74}$ & $20.18\tablesd{0.45}$ & $3.52\tablesd{1.17}$ & $0.65\tablesd{0.23}$ \\
60.21 & $93.44\tablesd{0.75}$ & $19.40\tablesd{0.81}$ & $3.52\tablesd{0.78}$ & $0.91\tablesd{0.60}$ \\
150.45 & $183.74\tablesd{0.75}$ & $21.74\tablesd{0.90}$ & $4.17\tablesd{0.98}$ & $1.17\tablesd{0.78}$ \\
\bottomrule
\end{tabular*}
\end{table}

%% file: sec/supp/tables/hand_subsets.tex
\begin{table*}[!t]
\centering
\caption{Object-exposure subsets for additional hands.
Rates count each benchmark case separately.
Each policy adapts for 10k updates on the same 256 targets.
Results are reported for seed 0 for each hand.}
\label{tab:additional-hands-subsets}
\footnotesize
\setlength{\tabcolsep}{4pt}
\begin{tabular*}{\textwidth}{@{\extracolsep{\fill}}llccccccc@{}}
\toprule
& & & \multicolumn{3}{c}{Zero-shot} & \multicolumn{3}{c}{Adapted 10k} \\
\cmidrule(lr){4-6}\cmidrule(l){7-9}
Hand & Subset & Cases & SR & Strict-SR & HCR & SR & Strict-SR & HCR \\
\midrule
Allegro & Seen & 138 & $73.19$ & $69.57$ & $63.04$ & $89.86$ & $86.96$ & $85.51$ \\
 & Unseen, original sources & 55 & $23.64$ & $21.82$ & $12.73$ & $63.64$ & $60.00$ & $58.18$ \\
 & Unseen, additional sources & 63 & $23.81$ & $15.87$ & $7.94$ & $76.19$ & $74.60$ & $63.49$ \\
\midrule
Inspire & Seen & 138 & $66.67$ & $55.07$ & $44.20$ & $77.54$ & $76.09$ & $73.91$ \\
 & Unseen, original sources & 55 & $29.09$ & $25.45$ & $12.73$ & $49.09$ & $49.09$ & $41.82$ \\
 & Unseen, additional sources & 63 & $11.11$ & $6.35$ & $1.59$ & $74.60$ & $71.43$ & $60.32$ \\
\midrule
Shadow & Seen & 138 & $73.19$ & $61.59$ & $50.72$ & $91.30$ & $87.68$ & $81.88$ \\
 & Unseen, original sources & 55 & $18.18$ & $16.36$ & $10.91$ & $54.55$ & $50.91$ & $40.00$ \\
 & Unseen, additional sources & 63 & $7.94$ & $6.35$ & $0.00$ & $74.60$ & $73.02$ & $63.49$ \\
\midrule
XHand & Seen & 138 & $77.54$ & $68.12$ & $59.42$ & $87.68$ & $86.96$ & $85.51$ \\
 & Unseen, original sources & 55 & $23.64$ & $12.73$ & $10.91$ & $61.82$ & $60.00$ & $45.45$ \\
 & Unseen, additional sources & 63 & $12.70$ & $4.76$ & $0.00$ & $85.71$ & $84.13$ & $74.60$ \\
\bottomrule
\end{tabular*}
\end{table*}

%% file: sec/supp/tables/single_trajectory_adaptation.tex
\begin{table*}[!t]
\centering
\caption{Single-trajectory adaptation on all 256 benchmark cases.
Rates are three-seed mean $\pm$ sample SD in percent.
Mean adaptation time counts each trajectory fit once.
Independent evaluation takes about 60 to 67 seconds per trajectory.}
\label{tab:single-trajectory-adaptation}
\footnotesize
\setlength{\tabcolsep}{2pt}
\begin{tabular*}{\textwidth}{@{\extracolsep{\fill}}ccccccccccc@{}}
\toprule
 & & \multicolumn{3}{c}{All, 256 cases} & \multicolumn{3}{c}{Seen, 138 cases} & \multicolumn{3}{c}{Unseen, 118 cases} \\
\cmidrule(lr){3-5}\cmidrule(lr){6-8}\cmidrule(lr){9-11}
Updates & Time, s & Strict-SR & SR & HCR & Strict-SR & SR & HCR & Strict-SR & SR & HCR \\
\midrule
0 & 0.0 & $49.35\tablesd{3.54}$ & $56.51\tablesd{1.63}$ & $39.19\tablesd{1.37}$ & $73.43\tablesd{2.09}$ & $80.68\tablesd{1.67}$ & $64.25\tablesd{1.11}$ & $21.19\tablesd{5.29}$ & $28.25\tablesd{2.59}$ & $9.89\tablesd{2.45}$ \\
10 & 31.6 & $35.68\tablesd{1.58}$ & $41.80\tablesd{1.03}$ & $27.21\tablesd{1.48}$ & $54.83\tablesd{3.57}$ & $63.04\tablesd{2.17}$ & $45.89\tablesd{3.72}$ & $13.28\tablesd{3.53}$ & $16.95\tablesd{3.06}$ & $5.37\tablesd{1.96}$ \\
25 & 37.9 & $41.54\tablesd{0.60}$ & $47.66\tablesd{1.70}$ & $31.38\tablesd{0.60}$ & $63.29\tablesd{3.42}$ & $70.29\tablesd{2.90}$ & $53.62\tablesd{3.16}$ & $16.10\tablesd{2.94}$ & $21.19\tablesd{2.24}$ & $5.37\tablesd{2.98}$ \\
50 & 48.3 & $46.48\tablesd{2.56}$ & $50.52\tablesd{2.66}$ & $37.37\tablesd{0.23}$ & $70.05\tablesd{5.53}$ & $74.15\tablesd{4.82}$ & $60.63\tablesd{1.82}$ & $18.93\tablesd{0.98}$ & $22.88\tablesd{1.69}$ & $10.17\tablesd{1.69}$ \\
100 & 68.6 & $54.17\tablesd{1.85}$ & $59.11\tablesd{1.63}$ & $45.31\tablesd{1.56}$ & $75.85\tablesd{2.21}$ & $80.43\tablesd{2.90}$ & $71.50\tablesd{2.93}$ & $28.81\tablesd{1.47}$ & $34.18\tablesd{0.98}$ & $14.69\tablesd{0.49}$ \\
250 & 129.0 & $60.29\tablesd{2.29}$ & $65.23\tablesd{0.68}$ & $50.91\tablesd{1.58}$ & $80.68\tablesd{4.12}$ & $83.33\tablesd{2.51}$ & $77.05\tablesd{4.43}$ & $36.44\tablesd{4.48}$ & $44.07\tablesd{2.54}$ & $20.34\tablesd{2.24}$ \\
500 & 229.7 & $65.76\tablesd{3.69}$ & $70.57\tablesd{2.83}$ & $56.51\tablesd{3.50}$ & $81.40\tablesd{5.86}$ & $84.30\tablesd{5.86}$ & $79.71\tablesd{5.80}$ & $47.46\tablesd{4.48}$ & $54.52\tablesd{2.98}$ & $29.38\tablesd{3.42}$ \\
1000 & 431.1 & $71.35\tablesd{2.60}$ & $74.74\tablesd{2.77}$ & $66.02\tablesd{4.61}$ & $84.78\tablesd{3.16}$ & $86.96\tablesd{3.16}$ & $82.37\tablesd{3.99}$ & $55.65\tablesd{3.42}$ & $60.45\tablesd{3.53}$ & $46.89\tablesd{5.64}$ \\
\bottomrule
\end{tabular*}
\end{table*}

%% file: sec/supp/figures/adaptation_routes.tex
\begin{figure}[!t]
  \centering
  \includegraphics[width=\linewidth]{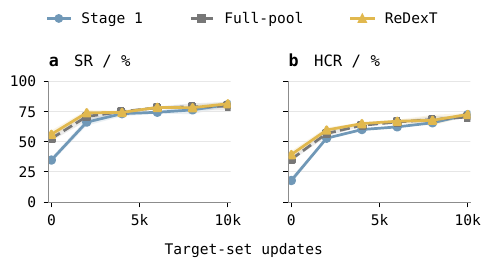}
  \caption{Shared target-set adaptation from three zero-shot checkpoints on 256 cases through 10k updates.
  Stage~1 uses 50k training updates before adaptation, and Full-pool and \sysname each use 100k.
  Lines and bands show mean SR and HCR with sample SD over three seeds.}
  \label{fig:adaptation-initializations}
\end{figure}

%% file: sec/supp/flashdex_adaptation.tex
\subsection{FlashDexRetarget Protocol and Timing}
\label{app:flashdex-adaptation}

Figure~\ref*{fig:adaptation-comparison}b of the submitted paper uses unassisted adaptation.
The assisted setting adds external object forces and torques during adaptation.
Both settings are evaluated without object assistance.
For seeds 43, 44, and 45, adaptation restores the actor, critics, temperature, and normalization state and uses fresh Adam at a fixed rate of $10^{-4}$ with an empty replay buffer.

Net time in Table~\ref{tab:flashdex-timing} starts before sampling, after initialization, checkpoint loading, and CUDA synchronization.
It includes compilation and logging along with replay filling, sampling, and updates.
Elapsed time runs from process launch to checkpoint saving.
Initialization of the unassisted runs takes $33.46\pm0.73$ minutes.

%% file: sec/supp/single_trajectory_adaptation.tex
\subsection{Single-Trajectory Adaptation}
\label{app:single-trajectory-adaptation}

Each \sysname fit starts from its training seed's zero-shot checkpoint, with an independent evaluation at update zero.
Table~\ref{tab:single-trajectory-adaptation} reports scores on all 256 benchmark cases per seed.
Adaptation time covers initialization and checkpoint saves, excluding evaluation, queueing, and cached IK generation.
From zero to 1,000 updates, 198 case-seed pairs newly meet the Strict-SR criterion and 29 cease to meet it.

\input{sec/supp/tables/single_trajectory_baselines}

For Table~\ref{tab:single-trajectory-baselines}, we align object references and scoring windows across methods.
Each fit uses 512 parallel environments on one RTX~4090.
FlashDexRetarget and ManipTrans adapts three pretrained checkpoints with a fixed adaptation seed.
The time targets are \sysname's mean adaptation times rounded to one decimal place.
The baselines use the first checkpoint saved after each time target.

\Needspace{5\baselineskip}
\sysname and FlashDexRetarget use Sharpa in MuJoCo-Warp and Isaac Sim, respectively.
FlashDexRetarget uses its original collision assets without object assistance.
ManipTrans uses Shadow in Isaac Gym, and its three unavailable inputs count as failures.

\sysname achieves the highest SR, Strict-SR, and HCR at both time targets in Table~\ref{tab:single-trajectory-baselines}.
Selecting the last checkpoint saved within $431.1$\,s for each \sysname fit yields $68.10\pm2.93\%$ Strict-SR and $59.51\pm3.95\%$ HCR.

%% file: sec/supp/tables/single_trajectory_baselines.tex
\begin{table}[!htbp]
\centering
\caption{Single-trajectory adaptation on 256 benchmark cases at two time targets.
Times are averaged over distinct fits from launch through checkpoint saving.
Evaluation is timed separately.
Rates are three-run means with sample SDs in percent.}
\label{tab:single-trajectory-baselines}
\footnotesize
\setlength{\tabcolsep}{2pt}
\begin{tabular*}{\linewidth}{@{\extracolsep{\fill}}lcccc}
\toprule
Method & Time, s & Strict-SR & SR & HCR \\
\midrule
\multicolumn{5}{@{}l}{Time target 129.0\,s} \\
\sysname & $128.98$ & \firstrank $60.29\tablesd{2.29}$ & \firstrank $65.23\tablesd{0.68}$ & \firstrank $50.91\tablesd{1.58}$ \\
FlashDexRetarget & $131.56$ & $25.13\tablesd{0.98}$ & $45.44\tablesd{5.53}$ & $13.93\tablesd{1.26}$ \\
ManipTrans & $129.80$ & $2.47\tablesd{0.81}$ & $15.76\tablesd{1.97}$ & $0.13\tablesd{0.23}$ \\
\midrule
\multicolumn{5}{@{}l}{Time target 431.1\,s} \\
\sysname & $431.13$ & \firstrank $71.35\tablesd{2.60}$ & \firstrank $74.74\tablesd{2.77}$ & \firstrank $66.02\tablesd{4.61}$ \\
FlashDexRetarget & $431.83$ & $40.76\tablesd{2.66}$ & $65.89\tablesd{5.42}$ & $19.92\tablesd{1.79}$ \\
ManipTrans & $431.89$ & $15.49\tablesd{0.60}$ & $28.12\tablesd{2.38}$ & $8.85\tablesd{1.37}$ \\
\bottomrule
\end{tabular*}
\end{table}

%% file: sec/supp/embodiments.tex
\subsection{Additional Hands}
\label{app:embodiments}
The four additional hands use separately trained policies and independently screened task pools.
Architecture, reward, curriculum, and stage budgets match the main setup, with 48,000 environments per hand.
Table~\ref{tab:embodiment-config} lists their pools and wrist coefficients for residual and noise scaling.
The finger coefficient and global multiplier remain one.
We adapt the final Stage~2 checkpoints on 256 targets with 8,192 environments and 24 steps per update.
Table~\ref{tab:additional-hands-subsets} breaks down the zero-shot and adapted results from main-paper Table~\ref*{tab:additional-hands} by object exposure.

At 10k adaptation, Strict-SR ranges from $49.09\%$ to $60.00\%$ on original-source unseen cases and $71.43\%$ to $84.13\%$ on additional-source cases.

%% file: sec/supp/threshold_sensitivity.tex
\subsection{Success Thresholds}
\label{app:threshold-sensitivity}

\begin{table}[!htbp]
  \centering
  \caption{Zero-shot success on the same rollouts.
  Mean error limits are $0.10$\,m and $0.50$\,rad for SR, and $0.05$\,m and $0.30$\,rad for Strict-SR.
  Rates are three-seed means with sample SDs in percent over 256 cases per seed.}
  \label{tab:threshold-sensitivity}
  \small
  \setlength{\tabcolsep}{3pt}
  \begin{tabular*}{\linewidth}{@{\extracolsep{\fill}}lcc@{}}
    \toprule
    Variant & SR $\uparrow$ & Strict-SR $\uparrow$ \\
    \midrule
    Stage~1 & $34.77\tablesd{2.07}$ & $26.82\tablesd{2.77}$ \\
    w/o control augmentation & $12.63\tablesd{0.98}$ & $5.08\tablesd{1.03}$ \\
    \midrule
    Stage~2 & $56.12\tablesd{3.13}$ & $48.70\tablesd{2.15}$ \\
    w/o task expansion & $40.62\tablesd{0.78}$ & $31.12\tablesd{0.60}$ \\
    w/o expansion augmentation & $35.29\tablesd{0.98}$ & $27.47\tablesd{0.45}$ \\
    \bottomrule
  \end{tabular*}
\end{table}

At the strict limits in Table~\ref{tab:threshold-sensitivity}, paired gains are $21.74\pm3.69$ points for Stage~1 augmentation, $17.58\pm1.56$ for task expansion, and $21.22\pm1.76$ for Stage~2 augmentation.

%% file: main.bbl
\begin{thebibliography}{34}
\providecommand{\natexlab}[1]{#1}
\providecommand{\url}[1]{\texttt{#1}}
\expandafter\ifx\csname urlstyle\endcsname\relax
  \providecommand{\doi}[1]{doi: #1}\else
  \providecommand{\doi}{doi: \begingroup \urlstyle{rm}\Url}\fi

\bibitem[Adalibieke et~al.(2026)Adalibieke, Han, Liu, Qin, and
  Yi]{adalibieke2026adadextrack}
Jianibieke Adalibieke, Qianwei Han, Xueyi Liu, Yuzhe Qin, and Li Yi.
\newblock Adadextrack: Dynamic modulation for adaptive and generalizable
  dexterous manipulation tracking.
\newblock In \emph{Proceedings of the IEEE/CVF Conference on Computer Vision
  and Pattern Recognition}, pages 28021--28031, 2026.

\bibitem[Alakuijala et~al.(2021)Alakuijala, Dulac-Arnold, Mairal, Ponce, and
  Schmid]{alakuijala2021residual}
Minttu Alakuijala, Gabriel Dulac-Arnold, Julien Mairal, Jean Ponce, and
  Cordelia Schmid.
\newblock Residual reinforcement learning from demonstrations.
\newblock \emph{arXiv preprint arXiv:2106.08050}, 2021.

\bibitem[Antotsiou et~al.(2018)Antotsiou, Garcia-Hernando, and
  Kim]{antotsiou2018task}
Dafni Antotsiou, Guillermo Garcia-Hernando, and Tae-Kyun Kim.
\newblock Task-oriented hand motion retargeting for dexterous manipulation
  imitation.
\newblock In \emph{European Conference on Computer Vision Workshops}, pages
  287--301. Springer, 2018.

\bibitem[Chao et~al.(2021)Chao, Yang, Xiang, Molchanov, Handa, Tremblay,
  Narang, Van~Wyk, Iqbal, Birchfield, Kautz, and Fox]{chao2021dexycb}
Yu-Wei Chao, Wei Yang, Yu Xiang, Pavlo Molchanov, Ankur Handa, Jonathan
  Tremblay, Yashraj~S. Narang, Karl Van~Wyk, Umar Iqbal, Stan Birchfield, Jan
  Kautz, and Dieter Fox.
\newblock {DexYCB}: A benchmark for capturing hand grasping of objects.
\newblock In \emph{Proceedings of the IEEE/CVF Conference on Computer Vision
  and Pattern Recognition (CVPR)}, pages 9044--9053, 2021.

\bibitem[Chen et~al.(2024)Chen, Wang, Yang, and Liu]{chen2024object}
Yuanpei Chen, Chen Wang, Yaodong Yang, and C~Karen Liu.
\newblock Object-centric dexterous manipulation from human motion data.
\newblock \emph{arXiv preprint arXiv:2411.04005}, 2024.

\bibitem[Handa et~al.(2020)Handa, Van~Wyk, Yang, Liang, Chao, Wan, Birchfield,
  Ratliff, and Fox]{handa2020dexpilot}
Ankur Handa, Karl Van~Wyk, Wei Yang, Jacky Liang, Yu-Wei Chao, Qian Wan, Stan
  Birchfield, Nathan Ratliff, and Dieter Fox.
\newblock Dexpilot: Vision-based teleoperation of dexterous robotic hand-arm
  system.
\newblock In \emph{2020 IEEE international conference on robotics and
  automation (ICRA)}, pages 9164--9170. IEEE, 2020.

\bibitem[Huang et~al.(2025)Huang, Yuan, Fu, and Lu]{huang2025efficient}
Ziye Huang, Haoqi Yuan, Yuhui Fu, and Zongqing Lu.
\newblock Efficient residual learning with mixture-of-experts for universal
  dexterous grasping.
\newblock In \emph{International Conference on Learning Representations}, pages
  87492--87510, 2025.

\bibitem[Jiang et~al.(2024)Jiang, Wang, Zhang, Wu, and
  Fei-Fei]{jiang2024transic}
Yunfan Jiang, Chen Wang, Ruohan Zhang, Jiajun Wu, and Li Fei-Fei.
\newblock Transic: Sim-to-real policy transfer by learning from online
  correction.
\newblock \emph{arXiv preprint arXiv:2405.10315}, 2024.

\bibitem[Jiang et~al.(2025)Jiang, Xie, Lin, Xu, Wan, Mandlekar, Fan, and
  Zhu]{jiang2025dexmimicgen}
Zhenyu Jiang, Yuqi Xie, Kevin Lin, Zhenjia Xu, Weikang Wan, Ajay Mandlekar,
  Linxi~Jim Fan, and Yuke Zhu.
\newblock Dexmimicgen: Automated data generation for bimanual dexterous
  manipulation via imitation learning.
\newblock In \emph{2025 IEEE International Conference on Robotics and
  Automation (ICRA)}, pages 16923--16930. IEEE, 2025.

\bibitem[Johannink et~al.(2019)Johannink, Bahl, Nair, Luo, Kumar, Loskyll,
  Ojea, Solowjow, and Levine]{johannink2019residual}
Tobias Johannink, Shikhar Bahl, Ashvin Nair, Jianlan Luo, Avinash Kumar,
  Matthias Loskyll, Juan~Aparicio Ojea, Eugen Solowjow, and Sergey Levine.
\newblock Residual reinforcement learning for robot control.
\newblock In \emph{2019 international conference on robotics and automation
  (ICRA)}, pages 6023--6029. IEEE, 2019.

\bibitem[Lee et~al.(2026)Lee, Kim, Hwang, Oh, Kim, Lee, Nahrendra, Choo, and
  Lee]{flashdexretarget26}
Kyungmin Lee, Sibeen Kim, Dongyoon Hwang, Yoonsang Oh, Donghu Kim, Youngdo Lee,
  I~Made~Aswin Nahrendra, Jaegul Choo, and Hojoon Lee.
\newblock {FlashDexRetarget}: Accelerating dexterous manipulation data
  generation through multi-motion retargeting.
\newblock \emph{arXiv preprint arXiv:2610.01849}, 2026.

\bibitem[Li et~al.(2025)Li, Li, Liu, Li, and Huang]{li2025maniptrans}
Kailin Li, Puhao Li, Tengyu Liu, Yuyang Li, and Siyuan Huang.
\newblock Maniptrans: Efficient dexterous bimanual manipulation transfer via
  residual learning.
\newblock In \emph{2025 IEEE/CVF Conference on Computer Vision and Pattern
  Recognition (CVPR)}, pages 6991--7003. IEEE, 2025.

\bibitem[Liu et~al.(2025)Liu, Adalibieke, Han, Qin, and Yi]{liu2025dextrack}
Xueyi Liu, Jianibieke Adalibieke, Qianwei Han, Yuzhe Qin, and Li Yi.
\newblock Dextrack: Towards generalizable neural tracking control for dexterous
  manipulation from human references.
\newblock In \emph{International Conference on Learning Representations}, pages
  85970--85994, 2025.

\bibitem[Liu et~al.(2024)Liu, Yang, Si, Liu, Li, Zhang, Liu, and
  Yi]{liu2024taco}
Yun Liu, Haolin Yang, Xu Si, Ling Liu, Zipeng Li, Yuxiang Zhang, Yebin Liu, and
  Li Yi.
\newblock {TACO}: Benchmarking generalizable bimanual {Tool-ACtion-Object}
  understanding.
\newblock In \emph{Proceedings of the IEEE/CVF Conference on Computer Vision
  and Pattern Recognition}, pages 21740--21751, 2024.

\bibitem[Mandi et~al.(2025)Mandi, Hou, Fox, Narang, Mandlekar, and
  Song]{mandi2025dexmachina}
Zhao Mandi, Yifan Hou, Dieter Fox, Yashraj Narang, Ajay Mandlekar, and Shuran
  Song.
\newblock Dexmachina: Functional retargeting for bimanual dexterous
  manipulation.
\newblock \emph{arXiv preprint arXiv:2505.24853}, 2025.

\bibitem[Pan et~al.(2025)Pan, Wang, Qi, Liu, Bharadhwaj, Sharma, Wu, Shi,
  Malik, and Hogan]{pan2025spider}
Chaoyi Pan, Changhao Wang, Haozhi Qi, Zixi Liu, Homanga Bharadhwaj, Akash
  Sharma, Tingfan Wu, Guanya Shi, Jitendra Malik, and Francois Hogan.
\newblock {SPIDER}: Scalable physics-informed dexterous retargeting.
\newblock \emph{arXiv preprint arXiv:2511.09484}, 2025.

\bibitem[Qin et~al.(2022)Qin, Wu, Liu, Jiang, Yang, Fu, and Wang]{qin2022dexmv}
Yuzhe Qin, Yueh-Hua Wu, Shaowei Liu, Hanwen Jiang, Ruihan Yang, Yang Fu, and
  Xiaolong Wang.
\newblock Dexmv: Imitation learning for dexterous manipulation from human
  videos.
\newblock In \emph{European Conference on Computer Vision}, pages 570--587.
  Springer, 2022.

\bibitem[Qin et~al.(2023)Qin, Yang, Huang, Van~Wyk, Su, Wang, Chao, and
  Fox]{qin2023anyteleop}
Yuzhe Qin, Wei Yang, Binghao Huang, Karl Van~Wyk, Hao Su, Xiaolong Wang, Yu-Wei
  Chao, and Dieter Fox.
\newblock Anyteleop: A general vision-based dexterous robot arm-hand
  teleoperation system.
\newblock \emph{arXiv preprint arXiv:2307.04577}, 2023.

\bibitem[Rana et~al.(2023)Rana, Xu, Tidd, Milford, and
  S{\"u}nderhauf]{rana2023residual}
Krishan Rana, Ming Xu, Brendan Tidd, Michael Milford, and Niko S{\"u}nderhauf.
\newblock Residual skill policies: Learning an adaptable skill-based action
  space for reinforcement learning for robotics.
\newblock In \emph{Conference on Robot Learning}, pages 2095--2104. PMLR, 2023.

\bibitem[Schulman et~al.(2017)Schulman, Wolski, Dhariwal, Radford, and
  Klimov]{schulman2017ppo}
John Schulman, Filip Wolski, Prafulla Dhariwal, Alec Radford, and Oleg Klimov.
\newblock Proximal policy optimization algorithms.
\newblock \emph{arXiv preprint arXiv:1707.06347}, 2017.

\bibitem[Shi et~al.(2026)Shi, Ye, Liu, Liu, Xu, He, Li, Chen, and
  Shen]{shi2026agile}
Jin-Chuan Shi, Binhong Ye, Tao Liu, Xiaoyang Liu, Yangjinhui Xu, Junzhe He,
  Zeju Li, Hao Chen, and Chunhua Shen.
\newblock {AGILE}: Hand-object interaction reconstruction from video via
  agentic generation.
\newblock In \emph{ACM SIGGRAPH 2026 Conference Papers}, pages 1--11. ACM,
  2026.

\bibitem[Silver et~al.(2018)Silver, Allen, Tenenbaum, and
  Kaelbling]{silver2018residual}
Tom Silver, Kelsey Allen, Josh Tenenbaum, and Leslie Kaelbling.
\newblock Residual policy learning.
\newblock \emph{arXiv preprint arXiv:1812.06298}, 2018.

\bibitem[Su et~al.(2026)Su, Westenbroek, Nagabandi, and Gupta]{su2026rfs}
Entong Su, Tyler Westenbroek, Anusha Nagabandi, and Abhishek Gupta.
\newblock {RFS}: Reinforcement learning with residual flow steering for
  dexterous manipulation.
\newblock In \emph{The Fourteenth International Conference on Learning
  Representations}, 2026.

\bibitem[Wan et~al.(2023)Wan, Geng, Liu, Shan, Yang, Yi, and
  Wang]{wan2023unidexgrasp++}
Weikang Wan, Haoran Geng, Yun Liu, Zikang Shan, Yaodong Yang, Li Yi, and He
  Wang.
\newblock Unidexgrasp++: Improving dexterous grasping policy learning via
  geometry-aware curriculum and iterative generalist-specialist learning.
\newblock In \emph{2023 IEEE/CVF International Conference on Computer Vision
  (ICCV)}, pages 3868--3879. IEEE, 2023.

\bibitem[Wang et~al.(2024)Wang, Qin, Kuang, Korkmaz, Gurumoorthy, Su, and
  Wang]{wang2024cyberdemo}
Jun Wang, Yuzhe Qin, Kaiming Kuang, Yigit Korkmaz, Akhilan Gurumoorthy, Hao Su,
  and Xiaolong Wang.
\newblock Cyberdemo: Augmenting simulated human demonstration for real-world
  dexterous manipulation.
\newblock In \emph{2024 IEEE/CVF Conference on Computer Vision and Pattern
  Recognition (CVPR)}, pages 17952--17963. IEEE, 2024.

\bibitem[Wang et~al.(2025)Wang, Zhang, Chao, Wen, Guo, and
  Xiang]{wang2025hocap}
Jikai Wang, Qifan Zhang, Yu-Wei Chao, Bowen Wen, Xiaohu Guo, and Yu Xiang.
\newblock {HO-Cap}: A capture system and dataset for 3d reconstruction and pose
  tracking of hand-object interaction.
\newblock In \emph{Advances in Neural Information Processing Systems Datasets
  and Benchmarks Track}, 2025.

\bibitem[Xiao et~al.(2026)Xiao, Lin, Peng, Xue, He, Luo, Xie, Hu, Fan, Shi,
  et~al.]{xiao2026self}
Wenli Xiao, Haotian Lin, Andy Peng, Haoru Xue, Tairan He, Zhengyi Luo, Yuqi
  Xie, Fengyuan Hu, Jim Fan, Guanya Shi, et~al.
\newblock Self-improving vision-language-action models with data generation via
  residual rl.
\newblock In \emph{International Conference on Learning Representations}, pages
  13209--13236, 2026.

\bibitem[Xu et~al.(2025)Xu, Chao, Bian, Mousavian, Wang, Gui, and
  Yang]{xu2025dexplore}
Sirui Xu, Yu-Wei Chao, Liuyu Bian, Arsalan Mousavian, Yu-Xiong Wang, Liangyan
  Gui, and Wei Yang.
\newblock Dexplore: Scalable neural control for dexterous manipulation from
  reference scoped exploration.
\newblock In \emph{Conference on Robot Learning}, pages 2184--2199. PMLR, 2025.

\bibitem[Xu et~al.(2023)Xu, Wan, Zhang, Liu, Shan, Shen, Wang, Geng, Weng,
  Chen, et~al.]{xu2023unidexgrasp}
Yinzhen Xu, Weikang Wan, Jialiang Zhang, Haoran Liu, Zikang Shan, Hao Shen,
  Ruicheng Wang, Haoran Geng, Yijia Weng, Jiayi Chen, et~al.
\newblock Unidexgrasp: Universal robotic dexterous grasping via learning
  diverse proposal generation and goal-conditioned policy.
\newblock In \emph{2023 IEEE/CVF Conference on Computer Vision and Pattern
  Recognition (CVPR)}, pages 4737--4746. IEEE, 2023.

\bibitem[Yuan et~al.(2025)Yuan, Mu, Tao, Fang, Zhang, and Su]{yuan2025policy}
Xiu Yuan, Tongzhou Mu, Stone Tao, Yunhao Fang, Mengke Zhang, and Hao Su.
\newblock Policy decorator: Model-agnostic online refinement for large policy
  model.
\newblock In \emph{International Conference on Learning Representations}, pages
  28129--28164, 2025.

\bibitem[Zhan et~al.(2024)Zhan, Yang, Zhao, Mao, Xu, Lin, Li, and
  Lu]{zhan2024oakink2}
Xinyu Zhan, Lixin Yang, Yifei Zhao, Kangrui Mao, Hanlin Xu, Zenan Lin, Kailin
  Li, and Cewu Lu.
\newblock {OAKINK2}: A dataset of bimanual hands-object manipulation in complex
  task completion.
\newblock In \emph{Proceedings of the IEEE/CVF Conference on Computer Vision
  and Pattern Recognition (CVPR)}, pages 445--456, 2024.

\bibitem[Zhao et~al.(2025)Zhao, Zhu, Chen, Li, Xie, Zhang, Ding, and
  Tomizuka]{zhao2025dexh2r}
Shuqi Zhao, Xinghao Zhu, Yuxin Chen, Chenran Li, Yichen Xie, Xiang Zhang,
  Mingyu Ding, and Masayoshi Tomizuka.
\newblock Dexh2r: Task-oriented dexterous manipulation from human to robots.
\newblock \emph{IEEE/ASME Transactions on Mechatronics}, 2025.

\bibitem[Zhu et~al.(2025)Zhu, Bai, Xiang, Cai, Chen, Li, Wang, Dong, Yang, Fan,
  et~al.]{zhu2025dexflywheel}
Kefei Zhu, Fengshuo Bai, YuanHao Xiang, Yishuai Cai, Xinglin Chen, Ruochong Li,
  Xingtao Wang, Hao Dong, Yaodong Yang, Xiaopeng Fan, et~al.
\newblock Dexflywheel: A scalable and self-improving data generation framework
  for dexterous manipulation.
\newblock \emph{Advances in Neural Information Processing Systems},
  38:\penalty0 4236--4265, 2025.

\bibitem[Zhu et~al.(2026)Zhu, Liu, Jain, Li, Noori, Lin, Zhao, Welsh, Verghese,
  Liu, et~al.]{zhu2026learning}
Xinghao Zhu, Zixi Liu, Shalin Jain, Chenran Li, Milad Noori, Michael~Andres
  Lin, Huihua Zhao, John Welsh, Mrinal Verghese, Wei Liu, et~al.
\newblock Learning dexterous manipulation using contact wrench guidance from
  human demonstration.
\newblock \emph{arXiv preprint arXiv:2607.00033}, 2026.

\end{thebibliography}
